%% file: iclr2027_conference.tex
\documentclass{article} % For LaTeX2e
\usepackage{iclr2027_conference,times}

\input{math_commands.tex}

\usepackage{hyperref}
\usepackage{url}

\usepackage{graphicx}
\usepackage{algorithm}
\usepackage{algpseudocode}
\usepackage{booktabs}
\usepackage{multirow}
\usepackage[table]{xcolor}
\usepackage{array}
\usepackage{tabularx}
\usepackage{amssymb} 
\usepackage{booktabs}
\usepackage[normalem]{ulem}

\newlength{\modelcolwidth}

\newlength{\paramcolwidth}
\newcolumntype{C}{>{\centering\arraybackslash}X}
\newcolumntype{G}{>{\columncolor{black!18}\bfseries\centering\arraybackslash}X}

\title{Perceiving Before Cognizing: Agentic Visual Enhancement for Robust Document Parsing}

\author{Boming Chen$^{\dag}$, Zining Wang, Da Zhang, Zhentao Guo, Jianqiang Liu$^{\ddag}$, Kai Zhou$^{\ast}$ \& Xiaoming Wei \\
Meituan\\
\texttt{\{chenboming,liujianqiang04,zhoukai03\}@meituan.com} \\
\And
Yuanqi Shao$^{\dag}$, Haijie Yuan, Yiming Zhang, Xiaohui Li, Fei Yin \& Cheng-Lin Liu$^{\ast}$ \\
State Key Laboratory of Multimodal Artificial Intelligence Systems \\
Institute of Automation, Chinese Academy of Sciences \\
\texttt{shaoyuanqi2024@ia.ac.cn  \quad\quad\quad  liucl@nlpr.ia.ac.cn} \\
\And
Project: \url{https://github.com/Nevar07/AgenticDoc}
}

\iclrfinalcopy % Uncomment for camera-ready version, but NOT for submission.
\begin{document}
{\let\thefootnote\relax\footnotetext{$^{\dag}$ These authors contributed equally.  $^{\ddag}$ Project leader. $^{\ast}$ Corresponding author.}}

\maketitle

\begin{abstract}
Modern document parsing models perform well on clean images but remain vulnerable to real-world visual degradations, motivating input enhancement to improve robustness across parsers. Yet document-dependent enhancement effects and potentially erroneous tool choices call for adaptive policies that can reassess intermediate results and explore alternative paths. We propose \emph{Perceiving Before Cognizing}, which defines visual enhancement before parsing as an independently learnable interactive decision-making task, using parsing utility to guide optimization and improve the accessibility of task-relevant visual evidence. We introduce the \emph{AgenticDoc} framework to support the reuse of this enhancement capability across parsers. To support policy learning for this task, we introduce \emph{Action-to-Token On-Policy Distillation} (A2T-OPD), which bridges the gap between action-level teacher supervision and token-level generative policy learning. AgenticDoc improves all 13 evaluated parsers on Wild-OmniDocBench by 7.15 on average, including an average gain of 7.44 across nine parsers not used for training feedback. Overall performance on OmniDocBench v1.6 documents is preserved, with an average score change of +0.41. On PureDocBench, average gains across ten parsers reach 2.48 across the three scenarios.

\end{abstract}

\section{Introduction}
\label{sec:introduction}

Document parsing models continue to set new benchmark records\citep{ouyang2024omnidocbenchbenchmarkingdiversepdf}, yet benchmarks such as Wild-OmniDocBench~\citep{li2026towardsrealworlddocument} show that a substantial robustness gap persists under real-world capture conditions: even when document content and semantic structure remain unchanged, visual variations can still cause parsing errors. Existing studies improve parsers' generalization across degradation scenarios primarily from the training-data side, through methods such as realistic scene synthesis, document-aware training, and targeted data optimization~\citep{wang2026mineru25propushinglimitsdatacentric,zhang2026paddleocrvl16expandingfrontierdocument}. Complementary to this direction, we focus on an opportunity for active intervention at inference time: before a document is passed to a downstream parsing model, can its visual presentation be improved so that the information already present becomes easier to recognize?

This question does not imply that every document should undergo enhancement. The benefit of an enhancement operation depends on the current image state, while the composition and execution order of operations also affect the final result. Unnecessary processing may even damage legible content and degrade parsing performance. Moreover, complex real-world degradations may extend beyond those encountered during training, making initial assessments and tool selection more prone to error. Document enhancement therefore requires both adaptive decisions about subsequent operations and stopping, informed by observed outcomes, and the flexibility to explore alternatives: reassessing intermediate results and revisiting earlier image states to pursue different enhancement paths rather than continuing along a fixed sequence.

We adopt the principle of \emph{Perceiving Before Cognizing}: learning to adaptively enhance task-relevant visual evidence before passing the document to a frozen parser. To this end, we introduce \emph{AgenticDoc}, a task-driven agent framework for visual enhancement in document parsing. It makes input-side perceptual enhancement measurable under an explicit parsing objective and allows the resulting capability to be shared across different parsing models. To support training and evaluation, we implement an interactive visual enhancement environment with controllable degradations and access to previously generated image states. During training, the resulting parsing performance provides task-level feedback for autonomous policy exploration. We further use the discrete action space formed by the enhancement tools to explore multi-step enhancement trajectories online, and construct an action-level teacher distribution at each state from the parsing returns of subsequent paths. To translate this supervision into updates of a generative agent, we propose \emph{Action-to-Token On-Policy Distillation} (A2T-OPD), which aligns the action-level teacher distribution with token-level decisions at states encountered during actual interaction.

Our main contributions are:
\begin{itemize}
    \item \textbf{A framework and interaction environment for visual enhancement.} We propose AgenticDoc, which organizes visual enhancement guided by parsing utility as an independently learnable capability reusable across parsers. Building on this framework, we implement an interactive enhancement environment in which an agent executes enhancement operations under controlled degradation conditions, revisits historical image states to explore alternative paths, and explores and learns policies from parsing feedback, providing a practical basis for training and evaluating this capability.

    \item \textbf{A2T-OPD for supervising generative decisions in the semantic action space.} We propose A2T-OPD, which uses a semantic action trie to decompose action-level teacher distributions into conditional token targets. It aligns these targets with student token predictions along on-policy trajectories, transferring search-derived action preferences to both tool selection and parameter decisions.

   \item \textbf{Robustness gains across diverse document parsers.} AgenticDoc improves all 13 evaluated parsers by 7.15 points on average on Wild-OmniDocBench, with an average gain of 7.44 points across the nine unseen parsers in training, while preserving overall performance on clean OmniDocBench v1.6 documents (+0.41 points on average). On PureDocBench, average gains across ten parsers reach 1.93, 2.27, and 3.24 points on the clean, digitally degraded, and real-world degraded subsets, respectively, demonstrating benefits across diverse document conditions.

\end{itemize}

\begin{figure}[t]
\centering
\includegraphics[width=0.9\linewidth]{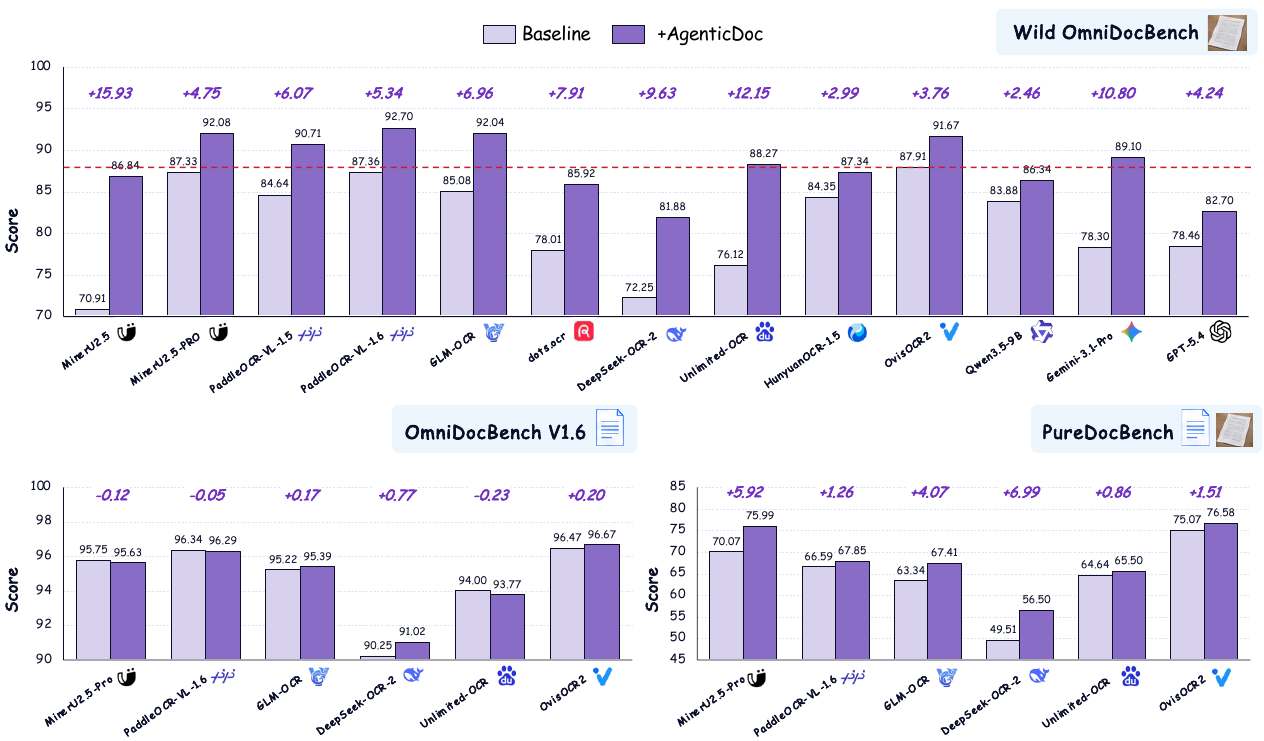}
% \vspace{-1.0em}
\caption{AgenticDoc improves diverse document parsers on Wild-OmniDocBench while preserving performance on OmniDocBench v1.6. Seven parsers surpass the best unenhanced baseline (red dashed line) when equipped with AgenticDoc. On PureDocBench, all displayed parsers also improve in average score across its clean, digitally degraded, and real degraded subsets.}
\label{fig:result}
% \vspace{-1.0em}
\end{figure}

\section{Related Work}
\label{sec:related-work}

\subsection{Document Parsing Benchmarks}
OmniDocBench~\cite{ouyang2024omnidocbenchbenchmarkingdiversepdf} has become a
widely recognized benchmark for document parsing, on which VLM-based methods
have continuously advanced the state of the art. Wild-OmniDocBench~\cite{li2026towardsrealworlddocument}
draws attention to the remaining failures in real-world scenarios by
photographing documents from OmniDocBench under diverse capture conditions.
More recently, PureDocBench~\cite{puredocbench} provides three subsets derived
from the same source documents: clean, digitally degraded, and real-world
degraded inputs, enabling controlled comparison across degradation settings.

\subsection{Document Parsing Models}
Representative document parsers include two-stage approaches such as the
PaddleOCR-VL series~\cite{cui2025paddleocr, cui2026paddleocrvl15multitask09bvlm} and
MinerU~\cite{wang2024mineruopensourcesolutionprecise, niu2025mineru25decoupledvisionlanguagemodel}
series, as well as end-to-end approaches such as
dots.ocr~\cite{li2025dotsocrmultilingualdocumentlayout} and the
DeepSeek-OCR series~\cite{wei2025deepseek,wei2026deepseek}.
Across these approaches, scaling training data and broadening its coverage
play a central role in improving parsing performance. Recent iterations
further emphasize data quality and hard-example refinement~\cite{wang2026mineru25propushinglimitsdatacentric,
zhang2026paddleocrvl16expandingfrontierdocument}. These efforts improve
parsers through training on larger and more diverse corpora. We pursue a complementary direction during inference: enhancing the input image before parsing with the parser frozen. AgenticDoc learns this input-side enhancement as a reusable policy that can benefit various parsers without retraining them.

\subsection{Image Restoration and Task-Driven Enhancement}

DocRes~\citep{zhangdocres2024} unifies multiple document restoration tasks, including dewarping, deshadowing, and deblurring, in a single prompt-conditioned model. For sequential image restoration, RL-Restore~\citep{yu2018crafting} learns a policy for selecting restoration tools, while AgenticIR~\citep{agenticir} evaluates intermediate results and can roll back and revise its restoration plan. AdaptiveISP~\citep{wang2024adaptiveisp} uses downstream object detection performance to guide the selection and configuration of image processing operations. In the context of document parsing, AgenticDoc learns an input enhancement policy from feedback provided by frozen parsers and evaluates whether it transfers to parsers that did not provide training feedback. A2T-OPD converts search-derived preferences over executable tool calls into supervision at the decision token positions.

\subsection{Reinforcement Learning and Distillation for Generative Policies}

Reinforcement learning and knowledge distillation provide complementary approaches to optimizing generative policies. Proximal Policy Optimization (PPO)~\citep{schulman2017proximal} provides a widely adopted framework for policy optimization using sampled returns. In LLMs, reinforcement learning has been applied to alignment with human preferences~\citep{ouyang2022training}, mathematical reasoning~\citep{shao2024deepseekmath}, and multi-turn tool use~\citep{jin2025search}. On-policy distillation (OPD) provides teacher supervision on student-generated sequences, mitigating the distribution mismatch between training and inference~\citep{DBLP:conf/iclr/AgarwalVZSGGB24}. SOD applies OPD to tool-using agents, adaptively weighting supervision across interaction steps to account for student--teacher divergence~\citep{zhong2026sodstepwiseonpolicydistillation}. Our work investigates how action-level supervision obtained through search and environment evaluation can support on-policy distillation of generative policies.

\begin{figure}[t]
\centering
\includegraphics[width=0.95\linewidth]{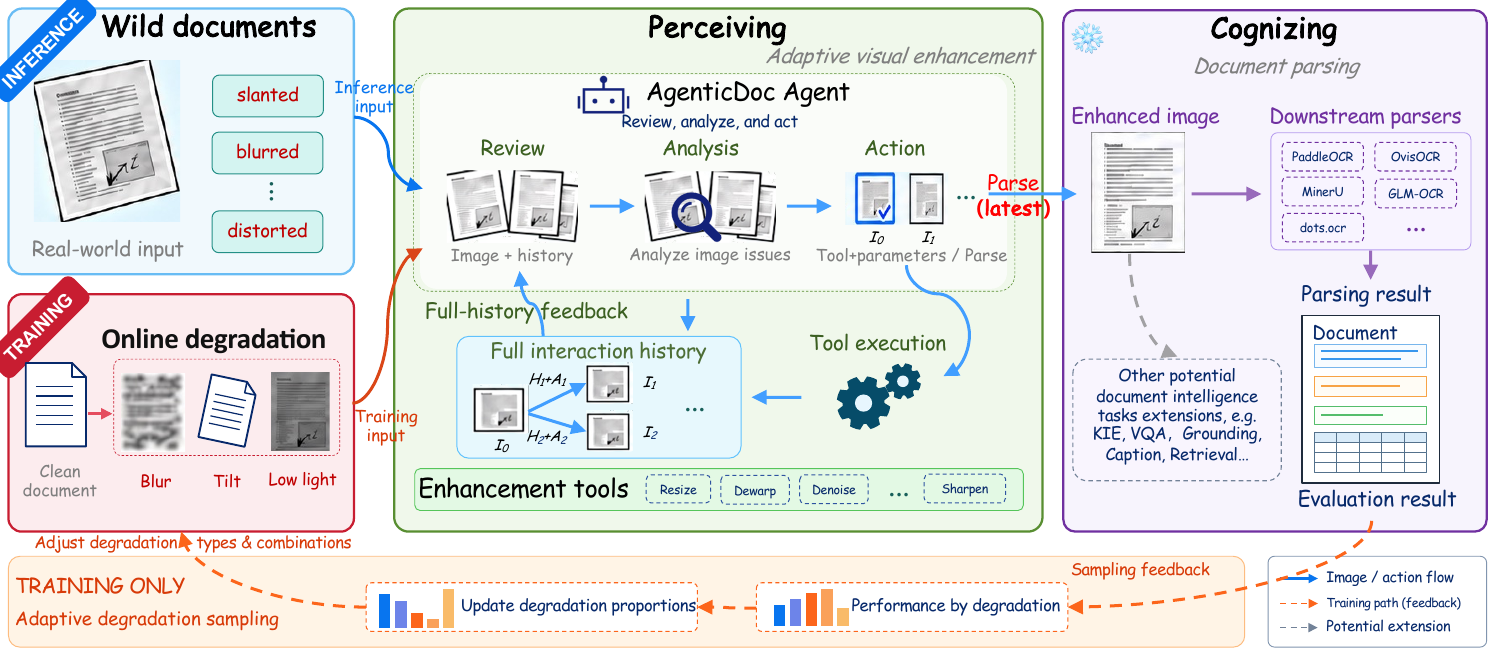}
% \vspace{-1.0em}
\caption{Overview of AgenticDoc framework. AgenticDoc decouples adaptive visual enhancement (\emph{Perceiving}) from document parsing (\emph{Cognizing}). 
Guided by image and action history, the agent either applies an enhancement tool to an image in its history or submits the current image for parsing.
All interactions are added to the history, forming an iterative enhancement loop. During training, clean documents are degraded online, and parsing feedback adaptively adjusts the sampling probabilities of degradation types and combinations. Orange dashed arrows denote this training-only feedback loop, while gray dashed arrows indicate potential applications beyond document parsing.
}
\label{fig:framework}
% \vspace{-1.0em}
\end{figure}

\section{Methods}

\subsection{AgenticDoc}
\label{sec:environment}

\subsubsection{Task formulation.}
We formulate document image enhancement as an interactive decision process.
At time $t$, the agent observes the current image $I_t$, the image--action
history $H_t$, and the action set $\mathcal A_t$. The history retains
the input, previously generated images, and the calls that produced
them. The agent samples
\begin{equation}
s_t = (I_t, H_t, \mathcal A_t),
\qquad
a_t \sim \pi_\theta(\cdot \mid s_t).
\end{equation}
The action set contains enhancement calls and \texttt{parse}. An enhancement
call $a_t$ specifies a configured tool and the image to which it is applied.
Let $i_t\in\{0,\ldots,t\}$ index the selected image among the current and
retained image states. Executing the call produces
\begin{equation}
I_{t+1} = f_{a_t}(I_{i_t}).
\end{equation}
The resulting image becomes the current observation and is added to the
history together with the executed call. Selecting $i_t=t$ continues the
current enhancement path, whereas selecting $i_t<t$ revisits an earlier
image to explore an alternative path. The \texttt{parse} action terminates the interaction and
returns the current image $I_T$ for downstream parsing.

\subsubsection{Online degradation--enhancement environment.}
To our knowledge, AgenticDoc is the first framework in document parsing to integrate online degradation with multi-step agentic enhancement. The environment can reproduce degradation patterns on
which the current policy underperforms. We represent it as
$\mathcal E = (\mathcal G, \mathcal F, \mathcal V_{\mathcal T})$,
where $\mathcal G$ is a controllable online degradation generator,
$\mathcal F$ is a set of executable enhancement operators, and
$\mathcal V_{\mathcal T}$ is a task-metric-based verifier.

\paragraph{Degradation operators.}
We integrate eight categories of degradation operators to simulate diverse
visual degradations encountered in real-world document capture and
processing, including blur, noise, geometric distortion, etc. Operators can be composed to produce compound degradations.
Through preliminary calibration experiments, we assign their parameter configurations to three severity levels based on the resulting drop in parsing performance, enabling controlled variation in degradation difficulty. The taxonomy and calibration procedure are detailed in Appendix~\ref{app:degradation_environment}.

\paragraph{Enhancement tools.}
We integrate tools for geometric correction, illumination and contrast
adjustment, denoising, sharpening, and resizing. These tools provide
complementary ways to improve the visual evidence available to downstream
parsers, but are not assigned to degradation types in a one-to-one mapping.
Their usefulness depends on the current image state and the effects of
preceding operations; the agent therefore selects and composes tools based
on the observed images. The enhancement operators are described in
Appendix~\ref{app:enhancement_tools}.

\paragraph{Task-dependent visual-quality proxy and verifier.}
We use downstream parsing scores as a proxy for document image quality. For image $I$ and task $\mathcal T$, we define task-dependent visual-quality $Q_{\mathcal T}$:
\begin{equation}
Q_{\mathcal T}(I)
=
\mathbb E_{m\sim\rho_{\mathcal T}}
\left[S_{\mathcal T}(m,I)\right],
\label{eq:task_dependent_quality}
\end{equation}
where $S_{\mathcal T}(m,I)$ is parser $m$'s task score and
$\rho_{\mathcal T}$ is a fixed distribution over the frozen parsers. For a
content-preserving action $a$, its task-level quality gain is
\begin{equation}
\Delta Q_{\mathcal T}(I,a)
=
Q_{\mathcal T}(f_a(I))-Q_{\mathcal T}(I).
\label{eq:quality_gain}
\end{equation}
The verifier computes these quantities from hidden target annotations and the
fixed parsers; a positive gain therefore indicates improved parsing utility,
not ground-truth perceptual quality. Verifier selection and isolation details
are provided in Appendix~\ref{app:adaptive_environment_details}.

\subsubsection{Agent--environment interaction.}
In AgenticDoc, given an input document image, the agent inspects the available visual evidence, analyzes image quality issues, selects an
enhancement tool and a current or historical image on which to execute it. The environment retains each result so
that the agent can continue processing it or revisit an earlier state to
try a different enhancement path. This interaction repeats until the agent
selects \texttt{parse}, after which the final image is passed to a downstream
parser. The same interaction loop therefore supports both training
interactions and the processing of real-world inputs.

During training, the degradation generator supplies controlled variations of clean documents, and the verifier evaluates the resulting images using OCR-derived pseudo-references to provide task feedback for policy learning. Recorded performance also guides dynamic degradation sampling toward the policy's current weaknesses while retaining broader coverage; details are provided in Appendix~\ref{app:adaptive_environment_details}.

\subsection{Data Construction}
\label{sec:data}

\paragraph{Data sources.}
We retain clean documents for which two OCR models produce matching parsing outputs and split them at the source-document level to prevent visual variants of the same content from crossing data splits. Training-time scoring parsers and held-out evaluation parsers are disjoint; selection and isolation details are given in Appendix~\ref{app:data_construction_details}.

\paragraph{SFT warm-start data.}
From approximately 1,000 base images, we generate degraded SFT examples and assign plausible action sequences using prior knowledge of tool behavior. These sequences warm-start degradation recognition and tool-call formatting; they are neither fixed degradation--action mappings nor optimal trajectories.

\paragraph{RL data.}
RL reuses the same base images with additional compound degradations and
provides no restoration sequences or optimal action labels. The policy
explores tool choice, order, and stopping online; OCR-derived pseudo-references is
used only to compute rewards and A2T-OPD supervision at visited states. Agent
outputs follow the standard ReAct~\cite{yao2023reactsynergizingreasoningacting} structure and the standard Qwen
function-call format. Further construction details are provided in
Appendix~\ref{app:data_construction_details}.

\begin{figure}[t]
\centering
\includegraphics[width=0.95\linewidth]{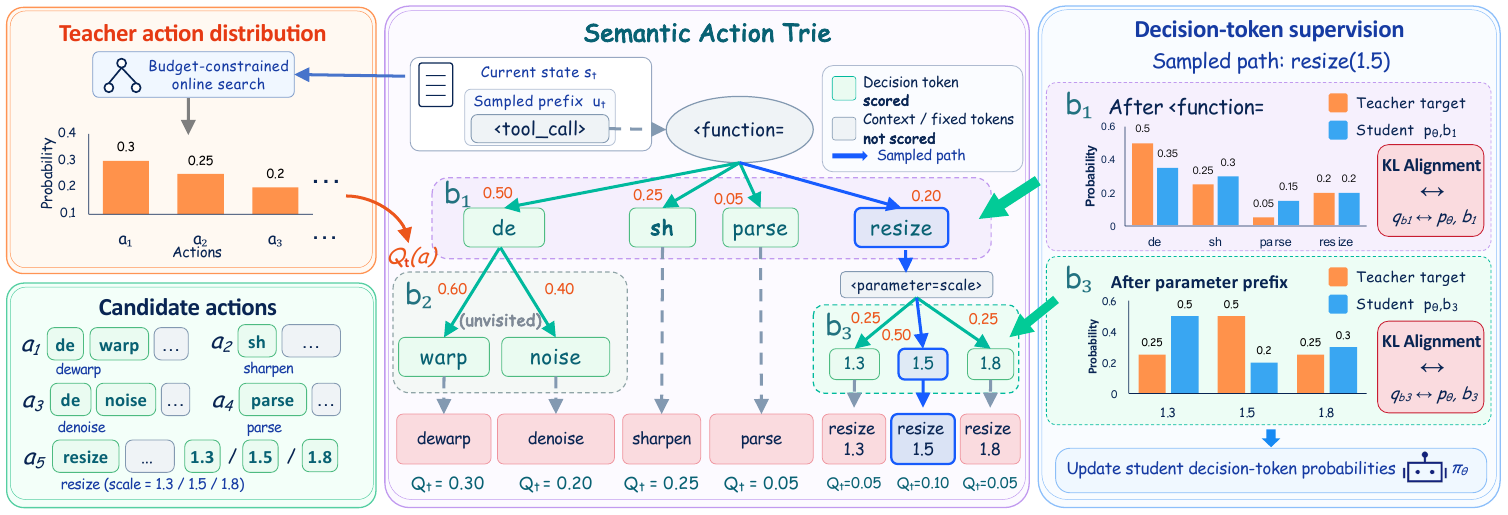}
% \vspace{-1.0em}
\caption{Illustration of A2T-OPD pipeline, with tokenization shown schematically. Semantic Action Trie converts action probabilities from budget-constrained search into conditional token targets by aggregating and normalizing probability mass at decision positions. Along the student's sampled trajectory, KL alignment supervises distributions over all legal child tokens at each visited decision position. For the sampled action \texttt{resize(1.5)}, distillation is applied at $b_1$ and $b_3$. Shared and fixed tokens remain part of the conditioning context without receiving direct distillation supervision.}
\label{fig:pipeline}
% \vspace{-1.0em}
\end{figure}

\subsection{A2T-OPD: Action-to-Token On-Policy Distillation}
\label{sec:a2t_opd}

Building on AgenticDoc's interactive environment and discrete enhancement tool space, we conduct budget-constrained online search over multi-step enhancement trajectories rooted at student-visited states. Candidate actions are evaluated by their downstream parsing returns over subsequent steps, yielding an action-level teacher distribution $Q_t$. Each candidate specifies the parameter values required for execution, and its probability reflects the relative preference inferred from search. The search procedure and construction of $Q_t$ are detailed in Appendix~\ref{app:a2t_teacher}.

We seek to exploit this distribution through on-policy distillation (OPD)~\citep{DBLP:conf/iclr/AgarwalVZSGGB24}, using relative preferences among candidate actions to provide additional supervision at student-visited states and complement policy optimization based solely on returns from executed actions. However, this action-level distribution does not directly specify the conditional token targets required by the generative student. Let $\mathcal A_t$ denote the set of complete executable actions, $\mathcal V$ the student vocabulary, and $c_{t,j}$ the current generation context. The teacher provides $Q_t\in\Delta(\mathcal A_t)$, whereas the student predicts $P_\theta(\cdot\mid c_{t,j})\in\Delta(\mathcal V)$. These distributions assign probability to different events, so direct KL alignment is not well-defined without establishing a common event correspondence:
\begin{equation}
\underbrace{
D_{\mathrm{KL}}\!\left(
\underbrace{Q_t(\cdot)}_{\text{complete actions }a\in\mathcal A_t}
\,\middle\|\,
\underbrace{P_\theta(\cdot\mid c_{t,j})}
_{\text{next tokens }v\in\mathcal V}
\right)
}_{\text{Direct alignment lacks a common event space}}.
\label{eq:action_token_gap}
\end{equation}
The mismatch extends beyond dimensionality: a complete action spans multiple tokens, and a token may be shared by multiple actions. Consequently, action probabilities and token probabilities do not admit a direct one-to-one correspondence. Applying token-level OPD to search-derived supervision therefore requires converting the distribution over complete actions into conditional token targets appropriate to each generation context. To this end, we propose \emph{\textbf{A}ction-to-\textbf{T}oken \textbf{O}n-\textbf{P}olicy \textbf{D}istillation} (A2T-OPD), which uses a \emph{Semantic Action Trie} to establish the correspondence between complete actions and local generation decisions, as illustrated in Figure~\ref{fig:pipeline}. The trie decomposes teacher action probabilities into conditional token targets that can be aligned with the student's local distributions under the same contexts.

\subsubsection{Semantic Action Trie}

To convert the teacher distribution over complete actions into conditional token distributions at generation positions, we use a trie~\citep{fredkin1960trie}. At tool-call step $t$, let $s_t$ denote the current state, $u_t$ the prefix generated by the student. We append the canonical call $\operatorname{canon}(a)$ of each candidate action $a\in\mathcal A_t$ to $u_t$, tokenize the resulting sequence, and merge shared token prefixes to construct a \emph{Semantic Action Trie}. Each candidate action specifies the parameter values required for execution. We define a \emph{decision node} $b$ as a token prediction position with at least two distinct candidate tokens, denote its candidate token set by $\mathcal T_b$, and collect all decision nodes in $\mathcal B_t$. 
% Here, $b$ identifies the position of the token to be predicted; the complete preceding generation prefix constitutes its prediction context.

For any decision node $b$, let $\mathcal A_b$ denote the candidate actions compatible with the preceding call prefix, and let $\mathcal A_{b,v}\subseteq\mathcal A_b$ contain those whose token at the current position is $v$. The candidate tokens partition $\mathcal A_b$ into disjoint subsets. We therefore construct a conditional token target by aggregating the teacher probability mass within each subset and normalizing over the current node:
\begin{equation}
Q_b(v)
=
\frac{\sum_{a\in\mathcal A_{b,v}}Q_t(a)}
     {\sum_{a\in\mathcal A_b}Q_t(a)},
\qquad v\in\mathcal T_b.
\label{eq:a2t_teacher_targets}
\end{equation}
This target is defined at nodes with positive total teacher probability mass and satisfies $\sum_{v\in\mathcal T_b}Q_b(v)=1$. It expresses the teacher's relative preferences over candidate tokens conditional on the preceding generation prefix. Thus, comparative information over complete actions becomes conditional supervision at individual decision positions, without requiring the teacher to provide next-token probabilities directly. This decomposition preserves the teacher probability of each complete action; construction details and a formal proof are provided in Appendix~\ref{app:a2t_trie}.
 
% The actual call may continue after the action has been uniquely identified, but subsequent tokens no longer distinguish among candidate actions. These tokens, together with other non-decision positions, remain part of the generation context without receiving separate distillation supervision from the action distribution.

\subsubsection{Distribution alignment at decision-token positions}

Along trajectories sampled from the student policy, we match every valid decision position to the trie. We denote the resulting set at interaction step $t$ by $\mathcal B_t^{\mathrm{vis}}\subseteq\mathcal B_t$ and apply distillation at these positions. For $b\in\mathcal B_t^{\mathrm{vis}}$, let $c_b$ denote the complete context containing $s_t$, $u_t$, and all prefix tool tokens. We normalize the student's predictions under this context over the same candidate set $\mathcal T_b$:
\begin{equation}
P_{\theta,b}(v)
=
\frac{\exp z_\theta(v\mid c_b)}
     {\sum_{w\in\mathcal T_b}\exp z_\theta(w\mid c_b)},
\qquad v\in\mathcal T_b,
\label{eq:a2t_student_distribution}
\end{equation}
where $z_\theta(v\mid c_b)$ is the student's next-token logit. The teacher target $Q_b$ and student distribution $P_{\theta,b}$ are now defined over the same candidate tokens under the same context, enabling alignment through KL divergence. All candidate tokens at each visited position participate in the alignment, rather than only the token sampled by the student. Averaging the alignment losses over all valid visited decision positions yields $\mathcal L_{\mathrm{A2T\text{-}OPD}}$(detailed in~\ref{app:training_details}). Teacher targets and sampled contexts are held fixed, while gradients through the student logits update the model parameters.

Finally, we jointly optimize A2T-OPD and critic-free PPO:
\begin{equation}
\mathcal L_{\mathrm{total}}
=
\lambda_{\mathrm{A2T\text{-}OPD}}
\mathcal L_{\mathrm{A2T\text{-}OPD}}
+
\lambda_{\mathrm{PPO}}\mathcal L_{\mathrm{PPO}}.
\label{eq:a2t_joint_objective}
\end{equation}
A2T-OPD transfers search-derived action preferences to decision tokens, while critic-free PPO uses task returns and invalid-call penalties to optimize interaction behavior and encourage correctly formatted tool calls with valid actions.

\section{Experiments}

\subsection{Experimental Setup}

\paragraph{Datasets and Evaluation.}  For each downstream parser, we compare performance on original images and images processed by AgenticDoc on three public benchmarks: Wild-OmniDocBench~\citep{li2026towardsrealworlddocument}, PureDocBench~\citep{puredocbench} and OmniDocBench v1.6~\citep{ouyang2024omnidocbenchbenchmarkingdiversepdf}, covering degraded and clean document images. Model parameters, inference settings, and scoring procedures are kept fixed within each comparison. All three benchmarks adopt the OmniDocBench metrics and evaluation framework; we follow their respective evaluation protocols. 

\paragraph{Implementation Details.} AgenticDoc is initialized from Qwen3.5-2B~\citep{qwen3.5}. During the RL process, we sample 4 trajectories per input image, with at most 3 enhancement budgets per trajectory. Training feedback is provided by four frozen downstream models: PaddleOCR-VL-1.6~\citep{zhang2026paddleocrvl16expandingfrontierdocument}, MinerU2.5-Pro~\citep{wang2026mineru25propushinglimitsdatacentric}, OvisOCR2~\citep{lu2026ovisocr2} and Unlimited-OCR~\citep{yin2026unlimitedocrworks}, covering mainstream modular expert VLM and End-to-End expert VLM approaches. The task scores of these models are used to construct rewards and search-derived teacher supervision during training. Additional details are provided in the appendix~\ref{app:training_details}.

\begin{table}[htbp]
\caption{Document parsing result of different models on Wild-OmniDocBench and OmniDocBench v1.6, before (Original) and after (+AD) applying AgenticDoc.
$\Delta$ denotes the score change.
$\dagger$ marks models that provided training feedback, and $*$ marks baseline results evaluated by us.}
\label{tab:omni}
\centering
\scriptsize
% \footnotesize
\renewcommand{\arraystretch}{1.25}
\setlength{\tabcolsep}{3pt}
\setlength{\aboverulesep}{0pt}
\setlength{\belowrulesep}{0pt}

\setlength{\modelcolwidth}{0.3\linewidth}
\setlength{\paramcolwidth}{0.1\linewidth}

% \fontsize{7.5pt}{10pt}\selectfont
\begin{tabularx}{\linewidth}{
    >{\raggedright\arraybackslash}p{\modelcolwidth}
    >{\centering\arraybackslash}p{\paramcolwidth}
    C C G C C G
}
    \toprule
    \multirow{2}{*}{%
        \shortstack[l]{%
            \textbf{Datasets} ($\rightarrow$) \\
            \textbf{Baselines} ($\downarrow$) /
            \textbf{Overall Scores} ($\rightarrow$)
        }%
    }
    & \multirow{2}{*}{\textbf{Params}}
    & \multicolumn{3}{c}{\textbf{Wild-OmniDocBench}}
    & \multicolumn{3}{c}{\textbf{OmniDocBench v1.6}} \\
    \cline{3-8}

    & & Original & +AD & \multicolumn{1}{c}{$\Delta$}
      & Original & +AD & \multicolumn{1}{c}{$\Delta$} \\

    \midrule
    \rowcolor[HTML]{ECEBFF}
    \multicolumn{8}{l}{\textbf{\textit{Pipeline Expert VLMs}}} \\

    MinerU2.5
    \cite{niu2025mineru25decoupledvisionlanguagemodel}
    & {1.2B} & 70.91 & 86.84 & +15.93 & 93.04 & 92.54 & -0.50 \\

    MinerU2.5-Pro$\dagger$
    \cite{wang2026mineru25propushinglimitsdatacentric}
    & {1.2B} & 87.33 & 92.08 & +4.75 & 95.75 & 95.63 & -0.12 \\

    PaddleOCR-VL-1.5
    \cite{cui2026paddleocrvl15multitask09bvlm}
    & {0.9B} & 84.64 & 90.71  & +6.07 & 94.93 & 94.94 & +0.01 \\

    PaddleOCR-VL-1.6$\dagger$
    \cite{zhang2026paddleocrvl16expandingfrontierdocument}
    & {0.9B} & 87.36 & 92.70 & +5.34 & 96.34 & 96.29 & -0.05 \\

    GLM-OCR
    \cite{duan2026glmocrtechnicalreport}
    & {0.9B} & 85.08 & 92.04 & +6.96 & 95.22 & 95.39 & +0.17 \\

    \midrule
    \rowcolor[HTML]{FDECEF}
    \multicolumn{8}{l}{\textbf{\textit{End-to-End Expert VLMs}}} \\

    dots.ocr
    \cite{li2025dotsocrmultilingualdocumentlayout}
    & {2.9B} & 78.01 & 85.92 & +7.91 & 90.77 & 90.49 & -0.28 \\

    DeepSeek-OCR-2
    \cite{wei2026deepseek}
    & {3B-A0.5B} & \,\,\,72.25$^{*}$ & 81.88 & +9.63 & 90.25 & 91.02 & +0.77 \\

    Unlimited-OCR$\dagger$
    \cite{yin2026unlimitedocrworks}
    & {3B-A0.5B} & 76.12 & 88.27 & +12.15 & 94.00 & 93.77 & -0.23 \\
    
    HunyuanOCR-1.5
    \cite{HunyuanOCR_1_5_2026}
    & {1B} & \,\,\,84.35$^{*}$ & 87.34 & +2.99 & 94.74 & 94.74 & 0.00 \\
    
    OvisOCR2$\dagger$
    \cite{lu2026ovisocr2}
    & {0.8B} & 87.91 & 91.67 & +3.76 & 96.47 & 96.67 & +0.20 \\

    \midrule
    \rowcolor[HTML]{ECFFEC}
    \multicolumn{8}{l}{\textbf{\textit{General VLMs}}} \\

    Qwen3.5-9B
    \cite{qwen3.5}
    & {9B} & \,\,\,83.88$^{*}$ & 86.34 & +2.46 & \,\,\,88.25$^{*}$ & 88.92 & +0.67 \\

    Gemini-3.1-Pro
    \cite{Gemini_3_1_2026}
    & {-} & \,\,\,78.30$^{*}$ & 89.10 & +10.80 & \,\,\,91.59$^{*}$ & 91.86 & +0.27 \\

    GPT-5.4
    \cite{openai2026gpt54}
    & {-} & \,\,\,78.46$^{*}$ & 82.70 & +4.24 & \,\,\,86.20$^{*}$ & 90.67 & +4.47 \\

    \bottomrule
\end{tabularx}
\end{table}

\subsection{Main Results}

\subsubsection{Performance across image conditions and unseen model transfer.}
Table~\ref{tab:omni} reports results on real-world document photographs and clean digital documents with largely corresponding content. On Wild-OmniDocBench, AgenticDoc improves all 13 downstream models by \textbf{7.15} on average, spanning pipeline expert models, end-to-end expert models, and general VLMs. After excluding the four models used to provide training feedback, \textbf{all nine remaining models improve 7.44 on average}, demonstrating the transferability of AgenticDoc. These gains are accompanied by largely preserved performance on clean documents: the average score change across all 13 models on OmniDocBench v1.6 is \textbf{+0.41}. Table~\ref{tab:pure} further evaluates the same document content under clean, digitally degraded, and real degraded conditions in PureDocBench. Averaged across all 10 models, the gains on these three subsets are \textbf{1.93}, \textbf{2.27}, and \textbf{3.24}, respectively. These results indicate that the benefits of AgenticDoc extend beyond degraded inputs to clean digital documents that remain challenging to parse.

\subsubsection{Efficiency Analysis}
\label{sec:efficiency_analysis}

On Wild-OmniDocBench, OmniDocBench v1.6, and PureDocBench,
AgenticDoc averages 1.67, 0.85, and 1.18 enhancement actions per
image, respectively, excluding \texttt{parse}.
The corresponding mean AgenticDoc runtimes are 1.52, 1.13,
and 1.61\,s per image.
These times include all policy-model calls actually executed
(including \texttt{parse}),
enhancement-tool execution, and final-image output, but exclude
downstream document parsing.

To assess the overall processing cost, we additionally measure parser runtimes on original and AgenticDoc-enhanced images from Wild-OmniDocBench and OmniDocBench v1.6.
Each parser follows its official pipeline with serial processing on a single NVIDIA A100-80GB GPU without competing workloads. OvisOCR2 uses vLLM; the other three parsers use Transformers.
The +AgenticDoc columns in Table~\ref{tab:processing_efficiency} combine the mean AgenticDoc runtime reported above with the measured parsing time on enhanced images.
We also apply a common repetition detector to identify repetitive output patterns in the parsers' outputs.

\begin{table*}[htbp]
\caption{
Processing time and repetitive-output statistics before and after AgenticDoc.
The +AD times combine enhancement and downstream parsing.
Repetition entries report the number of outputs flagged for repetition among
1,350 Wild-OmniDocBench pages. These times are intended to compare processing
costs with and without AgenticDoc under each parser's evaluation setup,
rather than to establish a general speed ranking across parsers.
}
\label{tab:processing_efficiency}
\centering
\scriptsize
\renewcommand{\arraystretch}{1.25}
\setlength{\tabcolsep}{3pt}
\setlength{\aboverulesep}{0pt}
\setlength{\belowrulesep}{0pt}

\setlength{\modelcolwidth}{0.2\linewidth}

\begin{tabularx}{\linewidth}{
    >{\raggedright\arraybackslash}p{\modelcolwidth}
    C C C C C C
}
    \toprule
    & \multicolumn{2}{c}{\textbf{OmniDocBench v1.6}}
    & \multicolumn{2}{c}{\textbf{Wild-OmniDocBench}}
    & \multicolumn{2}{c}{\textbf{Wild-OmniDocBench}} \\

    & \multicolumn{2}{c}{Time (s)}
    & \multicolumn{2}{c}{Time (s)}
    & \multicolumn{2}{c}{Repetitive outputs, $n$} \\

    \cmidrule(lr){2-3}
    \cmidrule(lr){4-5}
    \cmidrule(lr){6-7}

    \textbf{Parser}
    & Original & +AD
    & Original & +AD
    & Original & +AD \\
    \midrule

    MinerU2.5-Pro
    & 53.99 & 53.86
    & 56.78 & 51.93
    & 34 & 6 \\

    PaddleOCR-VL-1.6
    & 19.76 & 21.02
    & 39.17 & 22.89
    & 37 & 10 \\

    Unlimited-OCR
    & 45.14 & 45.25
    & 88.93 & 61.93
    & 143 & 73 \\

    OvisOCR2
    & 3.59 & 4.49
    & 8.14 & 7.86
    & 8 & 6 \\

    \bottomrule
\end{tabularx}
\end{table*}

On OmniDocBench v1.6, small reductions in parser runtime do not always offset the enhancement cost.
Across the four parsers, enhancement introduces an average relative processing overhead of $7.86\%$ on clean inputs.

On Wild-OmniDocBench, total processing time decreases by $20.98\%$ on average across the four parsers, even after accounting for the enhancement cost.
Inspection of the outputs indicates that degraded inputs often trigger lengthy repetitive generation, which becomes less frequent after enhancement.
Across the four parsers, the number of repetition-flagged outputs decreases from 222 to 95, a $57.21\%$ reduction. These results are consistent with reduced redundant decoding helping offset the enhancement cost.

% These results are consistent with reduced redundant decoding helping offset the enhancement cost.

\subsubsection{Improvements with limited training data.}
AgenticDoc is trained using only 1,000 source document images augmented through online degradation, with frozen downstream parsers. For comparison, PaddleOCR-VL-1.6~\cite{zhang2026paddleocrvl16expandingfrontierdocument} continues pre-training from PaddleOCR-VL-1.5~\cite{cui2026paddleocrvl15multitask09bvlm} on 16.8M samples, while MinerU2.5-Pro~\cite{wang2026mineru25propushinglimitsdatacentric} builds on MinerU2.5's Stage~0 checkpoint and expands the document parsing pre-training dataset from 6.9M to 65.5M samples. As shown in Table~\ref{tab:omni}, PaddleOCR-VL-1.5 with AgenticDoc achieves 90.71 on Wild-OmniDocBench, exceeding original PaddleOCR-VL-1.6 by \textbf{3.35}. Similarly, MinerU2.5 with AgenticDoc reaches 86.84, only \textbf{0.49} below original MinerU2.5-Pro. These results show that an enhancement policy learned from a small collection of source documents can enable existing parsers to approach or surpass the performance of counterparts optimized with millions of training samples under real-world degradation. AgenticDoc also provides gains of 5.34 and 4.75 for PaddleOCR-VL-1.6 and MinerU2.5-Pro, respectively, demonstrating that visual enhancement remains complementary to improvements in the underlying parsing models.

\begin{table}[htbp]
\caption{Document parsing result of different models on three scenarios of PureDocBench, before (Original) and after (+AD) applying AgenticDoc.
$\Delta$ denotes the score change.
$\dagger$ marks models that provided training feedback, and $*$ marks baseline results evaluated by us.}
\label{tab:pure}
\centering
\scriptsize
\renewcommand{\arraystretch}{1.25}
\setlength{\tabcolsep}{3pt}
\setlength{\aboverulesep}{0pt}
\setlength{\belowrulesep}{0pt}

\setlength{\modelcolwidth}{0.2\linewidth}

\begin{tabularx}{\linewidth}{
    >{\raggedright\arraybackslash}p{\modelcolwidth}
    C C G C C G C C G
}
    \toprule
    \multirow{2}{*}{%
        \shortstack[l]{%
            \textbf{Datasets} ($\rightarrow$) \\
            \textbf{Baselines} ($\downarrow$) /
            \textbf{Scores} ($\rightarrow$)
        }%
    }
    & \multicolumn{3}{c}{\textbf{Clean}}
    & \multicolumn{3}{c}{\textbf{Digital Degraded}}
    & \multicolumn{3}{c}{\textbf{Real Degraded}} \\
    \cline{2-10}

    & Original & +AD & \multicolumn{1}{c}{$\Delta$}
    & Original & +AD & \multicolumn{1}{c}{$\Delta$}
    & Original & +AD & \multicolumn{1}{c}{$\Delta$} \\

    \midrule
    MinerU2.5-Pro$\dagger$
    & 75.87 & 80.91 & +5.04 & 71.77 & 77.63 & +5.86 & 62.56 & 69.44 & +6.88 \\
    
    PaddleOCR-VL-1.6$\dagger$
    & \,\,\,71.99$^{*}$ & 73.81 & +1.82 & \,\,\,66.37$^{*}$ & 66.62 & +0.25 & \,\,\,61.41$^{*}$ & 63.13 & +1.72 \\

    GLM-OCR
    & 68.65 & 71.76 & +3.11 & 63.06 & 66.37 & +3.31 & 58.31 & 64.10 & +5.79 \\

    % \midrule
    DeepSeek-OCR-2
    & 55.53 & 61.74 & +6.21 & 49.41 & 56.80 & +7.39 & 43.60 & 50.96 & +7.36 \\

    Unlimited-OCR$\dagger$
    & \,\,\,72.70$^{*}$ & 72.57 & -0.13 & \,\,\,66.89$^{*}$ & 66.43 & -0.46 & \,\,\,54.34$^{*}$ & 57.50 & +3.16 \\    
    
    HunyuanOCR-1.5
    & \,\,\,73.27$^{*}$ & 73.06 & -0.21 & \,\,\,68.75$^{*}$ & 69.31 & +0.56 & \,\,\,59.61$^{*}$ & 61.02 & +1.41 \\

    OvisOCR2$\dagger$
    & 81.55 & 82.55 & +1.00 & 77.09 & 78.48 & +1.39 & 66.56 & 68.70 & +2.14 \\

    % \midrule
    Qwen3.5-9B
    & 73.87 & 74.09 & +0.22 & 73.34 & 73.56 & +0.22 & 65.45 & 67.07 & +1.62 \\

    Gemini-3.1-Pro
    & 70.04 & 73.48 & +3.44 & 69.28 & 73.85 & +4.57 & 71.98 & 71.57 & -0.41 \\

    GPT-5.4
    & \,\,\,67.91$^{*}$ & 66.74 & -1.17 & \,\,\,65.26$^{*}$ & 64.84 & -0.42 & \,\,\,53.07$^{*}$ & 55.78 & +2.71 \\

    \bottomrule
\end{tabularx}
\end{table}

\subsection{Ablation Studies}

\subsubsection{Policy Backends within AgenticDoc}

We fix AgenticDoc's operators, interaction budget, and execution environment, and vary only the policy backend. We compare no enhancement, random selection, four fixed operators, GPT-5.4, and our task-trained agent. All enhanced images are evaluated by the same four frozen parsers.

\begin{table}[htbp]
    \caption{
        Ablation of AgenticDoc policy-backends on Wild-OmniDocBench. Entries are Overall
        scores (\%); Avg is the unweighted mean of the four parsers. Bold indicates the best.
    }
    \label{tab:policy_backend_ablation}
    \centering
    \scriptsize
    \renewcommand{\arraystretch}{1.25}
    \setlength{\tabcolsep}{3pt}
    \setlength{\aboverulesep}{0pt}
    \setlength{\belowrulesep}{0pt}

    \setlength{\modelcolwidth}{0.28\linewidth}

    \begin{tabularx}{\linewidth}{
        >{\raggedright\arraybackslash}p{\modelcolwidth}
        C C C C C
    }
        \toprule
        \multirow{2}{*}{%
            \shortstack[l]{%
                \textbf{Evaluation Parsers} ($\rightarrow$) \\
                \textbf{Policy Backends} ($\downarrow$) /
                \textbf{Scores} ($\rightarrow$)
            }%
        }
        & \multicolumn{5}{c}{\textbf{Wild-OmniDocBench}} \\
        \cline{2-6}

        & \shortstack{PaddleOCRVL-1.6}
        & \shortstack{MinerU2.5-Pro}
        & \shortstack{Unlimited-OCR}
        & OvisOCR2
        & \multicolumn{1}{c}{Avg} \\
        \midrule

        \rowcolor[HTML]{ECEBFF}\multicolumn{6}{l}{\textbf{\textit{No Enhancement}}} \\
        Do Nothing        & 87.36 & 87.33 & 76.12 & 87.91 & 84.68 \\

        \midrule
        \rowcolor[HTML]{FDECEF}\multicolumn{6}{l}{\textbf{\textit{Non-Adaptive Policies}}} \\
        Random Choose              & 86.16~(-1.20) & 86.78~(-0.55) & 76.64~(+0.52) & 86.04~(-1.87) & 83.91~(-0.77) \\
        Fixed Action (Dewarp)      & 88.17~(+0.81) & 89.16~(+1.83) & 79.20~(+3.08) & 88.63~(+0.72) & 86.29~(+1.61) \\
        Fixed Action (Sharpen)     & 86.10~(-1.26) & 86.65~(-0.68) & 75.90~(-0.22) & 86.86~(-1.05) & 83.88~(-0.80) \\
        Fixed Action (Resize)      & 85.54~(-1.82) & 86.48~(-0.85) & 76.36~(+0.24) & 87.32~(-0.59) & 83.92~(-0.76) \\
        Fixed Action (Tone)        & 87.39~(+0.03) & 87.62~(+0.29) & 76.44~(+0.32) & 87.82~(-0.09) & 84.82~(+0.14) \\

        \midrule
        \rowcolor[HTML]{ECFFEC}\multicolumn{6}{l}{\textbf{\textit{Model-Based Policies}}} \\
        GPT-5.4                    & 90.92~(+3.56) & 90.76~(+3.43) & 83.63~(+7.51) & 89.86~(+1.95) & 88.79~(+4.11) \\
        \textbf{AgenticDoc (Ours)}
            & \textbf{92.70~(+5.34)} & \textbf{92.08~(+4.75)} & \textbf{88.27~(+12.15)}
            & \textbf{91.67~(+3.76)} & \textbf{91.18~(+6.50)} \\
        \bottomrule
    \end{tabularx}
\end{table}

As shown in Table~\ref{tab:policy_backend_ablation}, random selection scores 83.91, 0.77 below \textit{Do Nothing}, while
the best fixed operator, Dewarp, provides only a 1.61-point gain. GPT-5.4 improves the average by 4.11, demonstrating the compatibility of AgenticDoc to directly use
a general-purpose VLM as its policy. Our trained agent reaches \textbf{91.18}, improving over \textit{Do Nothing} and GPT-5.4 by \textbf{6.50} and \textbf{2.39}, respectively.
% , and raises all four parsers by 5.34, 4.75, 12.15, and 3.76. 
Since random selection hurts and fixed operators provide inconsistent gains, the improvement comes from conditionally selecting and stopping enhancement rather than applying a universal operation.

\subsubsection{Training methods}
Starting from the same SFT checkpoint, we compare five settings: SFT baseline, additional SFT on the highest-return paths identified by search from the joint PPO and A2T-OPD process (Search-SFT), PPO alone, A2T-OPD alone, and joint PPO and A2T-OPD training. All continued-training settings are trained on identical data and configurations for the same number of optimization steps.

Table~\ref{tab:training_ablation} shows that our full method achieves the highest scores across all four downstream parsers, increasing the average score from 87.46 at SFT initialization to\textbf{ 91.18 (+3.72)}. Removing A2T-OPD or PPO reduces the average score by 2.28 and 0.68, respectively, supporting the complementary roles of action-preference distillation and reward-based policy optimization. The full method also outperforms Search-SFT on all four parsers by \textbf{0.86} on average, demonstrating the benefit of our training strategy over additional supervised learning on the highest-return paths identified by search.

\begin{table}[htbp]
    \caption{
        Ablation of training methods on Wild-OmniDocBench. Entries are Overall
        scores (\%); Avg is the unweighted mean of the four parsers. Bold indicates the best.
    }
    \label{tab:training_ablation}
    \centering
    \scriptsize
    \renewcommand{\arraystretch}{1.25}
    \setlength{\tabcolsep}{3pt}
    \setlength{\aboverulesep}{0pt}
    \setlength{\belowrulesep}{0pt}

    \setlength{\modelcolwidth}{0.28\linewidth}

    \begin{tabularx}{0.98\linewidth}{
        >{\raggedright\arraybackslash}p{\modelcolwidth}
        C C C C C
    }
        \toprule
        \multirow{2}{*}{%
            \shortstack[l]{%
                \textbf{Evaluation Parsers} ($\rightarrow$) \\
                \textbf{Training Methods} ($\downarrow$) /
                \textbf{Scores} ($\rightarrow$)
            }%
        }
        & \multicolumn{5}{c}{\textbf{Wild-OmniDocBench}} \\
        \cline{2-6}

        & \shortstack{Paddle-VL-1.6}
        & \shortstack{MinerU2.5-Pro}
        & \shortstack{Unlimited-OCR}
        & OvisOCR2
        & \multicolumn{1}{c}{Avg} \\
        \midrule
        SFT baseline         & 88.91 & 88.94 & 84.11 & 87.89 & 87.46 \\
        PPO  & 90.71 (+1.80) & 90.32 (+1.38) & 84.66 (+0.55) & 89.89 (+2.00) & 88.90 (+1.44) \\   
        A2T-OPD & 92.07 (+3.16) & 91.82 (+2.88) & 87.40 (+3.29) & 90.70 (+2.81) & 90.50 (+3.04) \\
        Search-SFT & 91.50 (+2.59) & 91.59 (+2.65) & 87.49 (+3.38) & 90.68 (+2.79) & 90.32 (+2.86) \\
        \midrule
        \rowcolor[HTML]{F1ECF8}
        \textbf{PPO + A2T-OPD (Ours)} & \textbf{92.70 (+3.79)} & \textbf{92.08 (+3.14)} & \textbf{88.27 (+4.16)} & \textbf{91.67 (+3.78)} & \textbf{91.18 (+3.72)} \\
        \bottomrule
    \end{tabularx}
\end{table}

% \begin{table}[t]
%     \centering
%     \caption{
%         Ablation of training objectives on Wild-OmniDocBench.
%         All variants start from the same SFT checkpoint.
%         Search-SFT denotes additional supervised fine-tuning
%         on the highest-return action paths identified by search.
%     }
%     \label{tab:training_ablation}
%     \small
%     \setlength{\tabcolsep}{12pt}
%     \renewcommand{\arraystretch}{1.1}
%     \begin{tabular}{@{}lc@{}}
%         \toprule
%         Training Methods &  Score \\
%         \midrule
%         SFT baseline         & -- \\
%         Search-SFT          & -- \\
%         PPO                 & -- \\
%         A2T-OPD             & -- \\
%         \midrule
%         \textbf{PPO + A2T-OPD (Ours)} & -- \\
%         \bottomrule
%     \end{tabular}
% \end{table}

\section{Conclusion}

We introduced \emph{AgenticDoc}, a task-driven visual enhancement framework for document parsing in real-world conditions. Its interactive environment supports online degradation and retains the full interaction history. The agent review the history to select enhancement tools and parameters and decide when to stop, with the option to revisit earlier image states for trial-and-error exploration. We further introduced A2T-OPD, which converts search-derived action distributions into conditional token supervision along student-generated trajectories at decision token positions. Trained with online degradation, AgenticDoc improves diverse parsers under real-world degradation while preserving performance in clean scenarios. These findings support the principle of \emph{Perceiving Before Cognizing} in document parsing: an agentic visual enhancement policy can improve robustness across diverse downstream parsers without retraining them.

% \subsection*{Ethics statement}

% All document data used in this work were collected from publicly available
% open-source datasets and used in accordance with their respective licenses and
% terms of use. The visual assets used to instantiate degradation effects were
% collected internally and are used only to simulate visual degradation during
% data construction. This study does not involve human-subject experiments. To
% the best of our knowledge, the data, degradation assets, methodology, and
% intended research use do not introduce material privacy, safety, or other
% ethical risks.

% \subsection*{Reproducibility statement}

% We provide the task formulation, action-level teacher construction, Semantic
% Action Trie, optimization objectives, degradation taxonomy, enhancement
% operators, and data-construction procedure in the main text and appendices.
% Search uses $\delta=0.2$, $\tau=0.01$, and a reserved probability of
% $\varepsilon_t(a)=10^{-4}$ for each candidate action. SFT uses a batch size of
% 64 for 64 optimization steps with a learning rate of $10^{-4}$, while freezing
% the Qwen3.5 visual encoder and aligner. The same modules remain frozen during
% RL. Training is conducted on eight NVIDIA A100 80GB GPUs.

\bibliography{iclr2027_conference}
\bibliographystyle{iclr2027_conference}

\appendix
\section{Appendix}

\subsection{Adaptive Environment and Verifier Details}
\label{app:adaptive_environment_details}

\paragraph{Verifier selection and isolation.}
An independent validation set provides model-reliability evidence
$\mathcal E_{\mathcal T}$ for selecting the parsers used by the task proxy and
determining their weights $\rho_{\mathcal T}$. Selection is based on clean
OmniDocBench performance, after which both the parser set and its weights are
held fixed. Neither test data nor scores on degraded inputs or candidate
enhancement actions are used for selection or reweighting. The verifier
$\mathcal V_{\mathcal T}$ computes task scores from the target annotation $y$
and the frozen parsers; annotations and scores remain environment-side and
are not exposed to the agent.

\paragraph{Weakness reproduction and adaptive sampling.}
The environment associates task scores with recorded degradation
configurations to identify patterns that still yield poor parsing performance
after enhancement by the current policy. Scores on the corresponding clean
images serve as references, reducing confounding from document-content
difficulty. For an identified pattern, the environment can reproduce the same
degraded input to compare strategies and tool effects. It also perturbs
severity and parameters within the same or similar degradation compositions,
generates instances from different source documents, and increases their
sampling probability. As the policy improves, the environment reassesses
performance and updates its sampling focus while maintaining coverage of other
degradation patterns. The training distribution therefore follows current
policy weaknesses rather than a predetermined increase in degradation
severity.

\subsection{Construction of the Action-Level Teacher Distribution}
\label{app:a2t_teacher}

\paragraph{Budget-constrained return estimation.}
Let $h_t$ denote the remaining enhancement budget and $\mathcal S(s)$ the parsing score obtained from the frozen downstream parsing models. For an enhancement action $a$, let $\widehat{\Xi}_t(a;h_t)$ contain the evaluated search paths starting from $s_t$ with action $a$ and comprising at most $h_t$ enhancement operations. Search permits early termination, so any evaluated intermediate state can serve as a path endpoint. We estimate the return of $a$ by
\begin{equation}
\widehat U_t(a)
=
\max_{\xi\in\widehat{\Xi}_t(a;h_t)}
\left[
\mathcal S(s_{\xi}^{\mathrm{end}})
-
\mathcal S(s_t)
-
0.05\,|\xi|
\right],
\label{eq:app_teacher_utility}
\end{equation}
where $s_{\xi}^{\mathrm{end}}$ is the terminal state of path $\xi$, and $|\xi|$ counts its enhancement operations. The cost is set to $c_T=0.05$ per complete enhancement call. The stopping action, denoted by $a_{\mathrm{parse}}$, corresponds to an empty enhancement path and therefore has return $\widehat U_t(a_{\mathrm{parse}})=0$.

An evaluated action remains eligible even if its successors have not been expanded, since stopping immediately after its execution provides a valid path. Equation~\eqref{eq:app_teacher_utility} thus accounts for both immediate and subsequent improvements within the remaining budget. It estimates the best return among explored paths without assuming exhaustive search or global optimality.

\paragraph{Teacher probability assignment.}
Let $\mathcal A_t^{\mathrm{eval}}\subseteq\mathcal A_t$ contain the actions with valid return estimates, including $a_{\mathrm{stop}}$. We define the best estimated return and the near-optimal action set as
\begin{equation}
\begin{aligned}
\widehat U_t^\star
&=
\max_{a\in\mathcal A_t^{\mathrm{eval}}}
\widehat U_t(a),
&\mathcal N_t
=
\left\{
a\in\mathcal A_t^{\mathrm{eval}}:
\widehat U_t(a)\geq \widehat U_t^\star-\delta
\right\},
\end{aligned}
\label{eq:app_near_optimal_actions}
\end{equation}
where $\delta\geq 0$ is the return tolerance. The availability of the stopping action ensures that $\mathcal N_t$ is nonempty.

We reserve a small positive probability $\varepsilon_t(a)$ for each candidate, with
$\varepsilon_t^\Sigma
=\sum_{a\in\mathcal A_t}\varepsilon_t(a)<1$,
and allocate the remaining mass over $\mathcal N_t$:
\begin{equation}
Q_t(a)
=
\varepsilon_t(a)
+
(1-\varepsilon_t^\Sigma)
\begin{cases}
\displaystyle
\frac{
\exp\!\left(
(\widehat U_t(a)-\widehat U_t^\star)/\tau
\right)
}{
\sum_{a'\in\mathcal N_t}
\exp\!\left(
(\widehat U_t(a')-\widehat U_t^\star)/\tau
\right)
},
& a\in\mathcal N_t,\\[12pt]
0,
& a\notin\mathcal N_t,
\end{cases}
\label{eq:app_teacher_distribution}
\end{equation}
where $\tau>0$ controls the concentration of the return-based allocation. This construction gives a normalized distribution with positive support over $\mathcal A_t$. Actions outside $\mathcal N_t$, including those without valid return estimates, receive only their reserved probabilities. Missing evaluations are therefore not treated as zero returns. All probability allocations operate on complete tool--parameter configurations.

Algorithm~\ref{alg:teacher_distribution} summarizes the construction
of the budget-conditioned teacher distribution from an evaluated search
tree. Here, $S(v)$ is the parsing score of node $v$,
$\mathcal A_{\mathrm{enh}}$ contains the six searched enhancement
actions, and $\operatorname{Prev}(v)$ denotes the preceding enhancement
action. For a root without a preceding action,
$\operatorname{Prev}(v)=\varnothing$.

\begin{algorithm}[t]
\caption{
Budget-conditioned construction of the teacher distribution}
\label{alg:teacher_distribution}
\small
\algrenewcommand\alglinenumber[1]{%
    \scriptsize #1:}
\begin{algorithmic}[1]
\Require Evaluated tree $T$, current node $v$, remaining budget $b\geq 1$
\Require Enhancement actions $\mathcal A_{\mathrm{enh}}$;
         parameters $c_T,\delta,\tau,
         \epsilon_{\mathrm{normal}},\epsilon_{\mathrm{rep}},\rho$
\Ensure Teacher distribution $Q_t(\cdot\mid v,b)$

\Function{ActionValues}{$T,v,h$}
    \State $U[\texttt{parse}] \gets 0$
    \For{$a\in\mathcal A_{\mathrm{enh}}$}
        \If{$a=\operatorname{Prev}(v)$ \textbf{or}
            no evaluated child exists for $(v,a)$}
            \State $U[a]\gets\bot$
                \Comment{Unavailable}
        \Else
            \State $u\gets\operatorname{Child}(T,v,a)$
            \State $U[a]\gets S(u)-S(v)-c_T
                   +$ \Call{Value}{$T,u,h-1$}
        \EndIf
    \EndFor
    \State \Return $U$
\EndFunction

\Statex
\Function{Value}{$T,v,h$}
    \Comment{Memoized by $(v,h)$ for fixed $T$}
    \If{$h=0$}
        \State \Return $0$
    \EndIf
    \State $U\gets$ \Call{ActionValues}{$T,v,h$}
    \State \Return $\max_{a:\,U[a]\neq\bot} U[a]$
\EndFunction

\Statex
\State $U\gets$ \Call{ActionValues}{$T,v,b$}
\State $\mathcal A\gets
       \mathcal A_{\mathrm{enh}}\cup\{\texttt{parse}\}$
\State $\mathcal A_{\mathrm{valid}}
       \gets\{a\in\mathcal A:U[a]\neq\bot\}$
\State $U_{\max}\gets
       \max_{a\in\mathcal A_{\mathrm{valid}}}U[a]$
\State $\mathcal N\gets
       \{a\in\mathcal A_{\mathrm{valid}}:
         U[a]\geq U_{\max}-\delta\}$

\For{$a\in\mathcal A$}
    \State $f_a\gets\epsilon_{\mathrm{rep}}$
        if $a=\operatorname{Prev}(v)$,
        else $\epsilon_{\mathrm{normal}}$
    \State $w_a\gets
        \exp\!\bigl((U[a]-U_{\max})/\tau\bigr)$
        if $a\in\mathcal N$, else $0$
\EndFor

\State $M\gets 1-\rho-\sum_{a\in\mathcal A}f_a$
\State $Z\gets\sum_{a\in\mathcal A}w_a$
\State \textbf{assert} $M>0$
\For{$a\in\mathcal A$}
    \State $Q_t(a\mid v,b)\gets f_a+M\,w_a/Z$
\EndFor
\State $Q_t(\texttt{rotate}\mid v,b)\gets\rho$
\State \Return $Q_t(\cdot\mid v,b)$
\end{algorithmic}
\end{algorithm}

\subsection{Semantic Action Trie: Construction Details and Probability Preservation}
\label{app:a2t_trie}

The construction uses a fixed parameter ordering in $\operatorname{canon}(a)$. We check that complete candidate encodings are pairwise distinct and that none is a prefix of another, ensuring that each candidate can be uniquely identified by its token path. Candidates sharing a tool name remain distinct until their parameter configurations are resolved. Accordingly, trie construction stops along a path only when the complete tool--parameter configuration is uniquely identified within $\mathcal A_t$.

We establish the probability-preservation property of the conditional targets in Equation~\eqref{eq:a2t_teacher_targets}. The definitions of $b$, $\mathcal T_b$, $\mathcal A_b$, and $\mathcal A_{b,v}$ are inherited directly from the main text.

\paragraph{Proposition: Teacher probability preservation.}
For any $a\in\mathcal A_t$ with $Q_t(a)>0$, let $\mathcal B(a)$ denote the decision nodes traversed until $a$ is uniquely identified, and let $v_{a,b}$ be its corresponding token at node $b$. Under the distinguishability conditions above,
\begin{equation}
Q_t(a)
=
\prod_{b\in\mathcal B(a)}
Q_b(v_{a,b}).
\label{eq:app_teacher_probability_preservation}
\end{equation}

\noindent\textit{Proof.}
Order the nodes in $\mathcal B(a)$ as $(b_1,\ldots,b_K)$.
Let $\mathcal C_0=\mathcal A_t$ and
$\mathcal C_i=\mathcal A_{b_i,v_{a,b_i}}$
be the compatible candidate set after the $i$-th decision.
For any candidate subset $\mathcal C$, write its teacher probability mass as
$M_t(\mathcal C)=\sum_{a'\in\mathcal C}Q_t(a')$.

Between consecutive decision nodes, all compatible candidates share the same tokens, so their set remains unchanged. Hence,
$\mathcal A_{b_i}=\mathcal C_{i-1}$.
At the point of unique identification,
$\mathcal C_K=\{a\}$.
Since $a$ belongs to every set along its path and $Q_t(a)>0$, all relevant probability masses are positive. Substituting Equation~\eqref{eq:a2t_teacher_targets} gives
\begin{equation}
\begin{aligned}
\prod_{i=1}^{K}Q_{b_i}(v_{a,b_i})
&=
\prod_{i=1}^{K}
\frac{M_t(\mathcal C_i)}
     {M_t(\mathcal C_{i-1})}
=
\frac{M_t(\{a\})}
     {M_t(\mathcal A_t)}
=
Q_t(a).
\end{aligned}
\label{eq:app_telescoping_proof}
\end{equation}
For a singleton candidate set, the empty product equals $1$, matching its sole action's teacher probability. This completes the proof.

At a non-decision position, the compatible set is unchanged and the corresponding conditional probability is $1$. The same holds for the canonical continuation after a complete action has been uniquely identified. Omitting these positions therefore leaves the factorization unchanged. Such omission concerns only distillation supervision: generation must still complete the call, and preceding tokens remain part of the prediction context.

\subsection{Training and Implementation Details}
\label{app:training_details}

\paragraph{Critic-free PPO.}
We adopt a critic-free variant of PPO that retains the clipped probability-ratio objective and uses returns computed from sampled trajectories as policy-update weights, without learning a value function. Process rewards combine changes in parsing scores, enhancement costs, and penalties for invalid calls. Since the agent can revisit historical images, returns are accumulated along the image-dependency path leading to the final output, preventing gains from unrelated enhancement branches from being attributed to the current action. Actions on discarded branches retain their local negative feedback. We normalize returns by their running root mean square without mean subtraction, preserving the signs of positive and negative returns. Generated tokens within the same assistant response share the corresponding return weight, while environment observations are excluded from the policy loss.

This design is suited to the short interaction horizon of our task: each trajectory contains at most three enhancement operations, and the environment can evaluate parsing performance before and after each operation. Returns can therefore be computed directly from observed execution outcomes, without bootstrapping unobserved future returns from a learned value function. This avoids the training overhead and approximation errors associated with an additional value model while retaining PPO's clipping mechanism for moderating policy updates.

\paragraph{Optimization objective.}
A2T-OPD uses an equally weighted mixture of forward and reverse KL divergences. Following the notation in the main text, the local distillation loss at each valid decision position $b$ matched along a student-generated trajectory is
\begin{equation}
\ell_b
=
\frac{1}{2}
D_{\mathrm{KL}}\!\left(Q_b\,\|\,P_{\theta,b}\right)
+
\frac{1}{2}
D_{\mathrm{KL}}\!\left(P_{\theta,b}\,\|\,Q_b\right).
\label{eq:app_mixed_kl}
\end{equation}
Both terms are computed over the candidate token set $\mathcal T_b$. The forward term penalizes insufficient student probability on candidates favored by the teacher, while the reverse term penalizes excessive student probability on candidates assigned low teacher probability. 

Averaging the local losses $\ell_b$ over all valid decision positions yields
\begin{equation}
\mathcal L_{\mathrm{A2T\text{-}OPD}}
=
\frac{1}{N_{\mathrm{valid}}}
\sum_{i=1}^{N}
\sum_{t=1}^{T_i}
\sum_{b\in\mathcal B_{i,t}^{\mathrm{vis}}}
\ell_b .
\label{eq:appendix_a2t_opd_aggregated_loss}
\end{equation}
Here, $N$ is the number of sampled trajectories, $T_i$ is the number
of states retained for distillation in trajectory $i$, and
$\mathcal B_{i,t}^{\mathrm{vis}}$ contains the valid visited decision
positions at its $t$-th retained state. $N_{\mathrm{valid}}$ denotes
the total number of these positions across the batch.

The resulting $\mathcal L_{\mathrm{A2T\text{-}OPD}}$ is jointly optimized with $\mathcal L_{\mathrm{PPO}}$ as specified in Equation~\eqref{eq:a2t_joint_objective}. Teacher targets remain fixed during optimization, and gradients propagate only through the student distributions. The KL regularizer relative to the frozen reference policy is included in the PPO objective and is computed separately from this teacher--student distribution alignment.

\paragraph{Training configuration.}
Starting from the SFT initialization, we perform full-parameter training using AdamW with a learning rate of $10^{-5}$. Each batch of newly sampled trajectories is reused for two PPO update epochs. In the joint objective, we set $\lambda_{\mathrm{PPO}}=1$ and $\lambda_{\mathrm{A2T\text{-}OPD}}=0.01$.

\section{Effect of Enhancement Action Order}
\label{app:action_order}

To support the statement in the main text that the composition and execution
order of enhancement operations can affect the final result, we conduct a
counterfactual analysis using 488 stored recovery search trees. Search uses a
beam width of 3 and a maximum depth of 3. Among these trees, 449 have a best
trajectory containing at least two enhancement actions. In 208 of them
($46\%$), search also explores trajectories with the same action multiset as
the best trajectory but a different execution order, yielding 244 comparable
counterfactual path pairs.

Let
$\Delta=Q(\tau_{\mathrm{best}})-Q(\tau_{\mathrm{perm}})$ denote the final-score
difference between the best trajectory and a trajectory that permutes the same
action set. For two-action trajectories, we compare $AB$ with $BA$. For
three-action trajectories, we also compare adjacent swaps while holding the
other action and positions fixed. Table~\ref{tab:action_order} reports the
corresponding descriptive statistics.

\begin{table*}[t]
    \centering
    \caption{Descriptive results for counterfactual enhancement-action order.}
    \label{tab:action_order}
    \small
    \setlength{\tabcolsep}{5pt}
    \renewcommand{\arraystretch}{1.15}
    \begin{tabularx}{\textwidth}{@{}c p{0.22\textwidth} p{0.25\textwidth} X@{}}
        \toprule
        Actions & Counterfactual path pairs & Observation & Summary \\
        \midrule
        $2$
        & $94$ pairs; mean $\Delta=0.028$, maximum $\Delta=0.312$
        & $AB$ outperforms $BA$ in $47.2\%$ of comparisons, so the two directions have similar win rates
        & No stable global directional preference across images \\
        $3$
        & $150$ pairs; mean $\Delta=0.027$, maximum $\Delta=0.501$
        & Some adjacent action pairs show clear local order preferences, but the preferred direction varies with the action pair and image
        & Pair-specific local preferences exist, but there is no universal global ordering \\
        \bottomrule
    \end{tabularx}
\end{table*}

Table~\ref{tab:action_order} shows that a fixed direction does not provide a
stable benefit for two-action trajectories. With three actions, some adjacent
action pairs exhibit clearer local order preferences. Enhancement actions are
therefore generally non-commutative, but the data do not support a fixed global
order that applies to every image. The appropriate execution order depends on
the current image state and the preceding actions. Because permutations pruned
by beam search are not included, these observations apply only to the
counterfactual trajectories actually explored by search.

\section{Implementation Details of the Online Degradation--Interaction Environment}
\label{app:operators}

\subsection{Online Degradation Generation}
\label{app:degradation_environment}

At the beginning of each episode, $\mathcal G$ samples a clean document
$(I^\star, y) \sim \mathcal D_{\mathrm{clean}}$ and a degradation configuration
$\eta \sim P_{\mathrm{deg}}$.
It produces the initial image $I_0 = D_\eta(I^\star)$ using the composite
degradation operator $D_\eta$.
For the current execution, $\eta$ specifies the degradation types, levels,
and concrete parameters required to generate the image. Persistent records
used for subsequent adaptive sampling retain only the degradation types and
level ranges; they do not store exact hyperparameters for replaying the same
degradation instance. The sampling distribution $P_{\mathrm{deg}}$ can be
updated using training feedback to generate additional examples around the
model's current weaknesses.
All degradation operators share image input/output and parameter
configuration interfaces and can be uniformly composed into single- or
multi-degradation generation pipelines.
Degradation is applied only during initialization; subsequent image
changes result from the agent's tool actions.

\subsection{Degradation Taxonomy}
\label{app:degradation_taxonomy}

We organize the degradations in the online environment into eight categories
and 20 subtypes. Each subtype models a plausible failure mode arising during
document capture, transmission, resampling, or physical preservation, rather
than serving only as an abstract image perturbation.
Table~\ref{tab:degradation_taxonomy} summarizes the taxonomy and its
real-world correspondence.

\begin{table*}[t]
    \centering
    \caption{Taxonomy of the eight degradation categories and 20 subtypes,
    together with the real-world conditions they simulate.}
    \label{tab:degradation_taxonomy}
    \scriptsize
    \setlength{\tabcolsep}{4pt}
    \renewcommand{\arraystretch}{1.08}
    \begin{tabularx}{\textwidth}{@{}p{0.12\textwidth}p{0.22\textwidth}X@{}}
        \toprule
        Category & Degradation subtype & Real-world condition \\
        \midrule
        \multirow{4}{*}{Blur}
            & \path{gaussian_blur} & Uniform softening introduced by low-quality optics, scanner smoothing, or post-processing. \\
            & \path{motion_blur} & Directional streaking caused by camera shake or relative motion between the camera and document during exposure. \\
            & \path{camera_psf_blur} & Optical blur caused by lens aberrations and a non-ideal camera point-spread function. \\
            & \path{defocus_disk} & Out-of-focus blur when the document lies outside the camera's focal plane. \\
        \midrule
        Noise
            & \path{poisson_gaussian_noise} & Combined photon shot noise and sensor read noise in low-light or high-ISO capture. \\
        \midrule
        Compression
            & \path{jpeg_compress} & Blocking and ringing introduced by messaging platforms, cloud services, or repeated JPEG saving. \\
        \midrule
        Rotation
            & \path{right_angle_rotation} & A page stored at $90^{\circ}$, $180^{\circ}$, or $270^{\circ}$ after orientation metadata is lost during scanning or capture. \\
        \midrule
        \multirow{3}{*}{Geometry}
            & \path{light_rotation} & Small page skew caused by misaligned scanner feeding or slight camera roll. \\
            & \path{light_perspective} & Trapezoidal perspective distortion from oblique smartphone capture. \\
            & \path{uv_flow_warp} & Non-rigid deformation caused by curled or folded paper, or by curvature near a book binding. \\
        \midrule
        \multirow{4}{*}{Illumination}
            & \path{brightness_contrast_gamma} & Global brightness and contrast changes caused by underexposure, overexposure, or camera tone mapping. \\
            & \path{soft_shadow} & A soft local shadow cast by a hand, the capture device, or another object blocking the light source. \\
            & \path{lighting_map_overlay} & Spatially non-uniform illumination, highlights, or intensity gradients caused by lamps, window light, or reflections. \\
            & \path{vignetting} & Attenuation near page borders and corners caused by lens shading or partial occlusion. \\
        \midrule
        \multirow{3}{*}{Sampling/aliasing}
            & \path{downsample} & Resolution loss from low-resolution capture, thumbnail generation, or bandwidth-saving rescaling. \\
            & \path{aliasing} & Jagged character strokes and stair-step edges caused by insufficient sampling or repeated resizing. \\
            & \path{moire} & Interference patterns produced when photographing a display or printed halftone. \\
        \midrule
        \multirow{3}{*}{Document medium}
            & \path{paper_texture} & Fibers and background patterns from aged, recycled, or rough paper. \\
            & \path{ink_bleed} & Show-through from the reverse side of thin paper, or stroke spreading caused by ink diffusion and penetration. \\
            & \path{dirty_scanner} & Dust, fingerprints, stains, or scratches on the scanner platen or document surface. \\
        \bottomrule
    \end{tabularx}
\end{table*}

\subsection{Automatic Degradation-Level Calibration}
\label{app:degradation_levels}

\noindent\textbf{Calibration set.}
We select 200 clean document images from data disjoint from the test set and
require both PaddleOCR and OvisOCR2 to parse every image perfectly. This
criterion prevents pre-existing parsing errors from confounding the estimated
effect of a degradation.

\noindent\textbf{Parameter-based operators.}
For each degradation operator controlled by explicit hyperparameters, we
first partition its parameter range into fine-grained buckets. We then apply
only one degradation with one parameter bucket to the clean images and parse
the resulting images with the two fixed models. Based on the parsing
performance drop relative to the clean inputs, parameter buckets that are
adjacent or have similar effects are automatically merged into three levels:
L1 denotes no noticeable impact, L2 a mild impact, and L3 a marked impact.

\noindent\textbf{Asset-based operators.}
For degradations driven by external assets, such as warping and illumination
conditions, we apply each asset independently to 10 clean calibration images.
The asset is assigned to L1--L3 according to the parsing-performance drop of
the two models across these 10 images. The full calibration pipeline---from
degradation application and model inference to score aggregation and level
assignment---is automated and involves no manual visual inspection.

Table~\ref{tab:degradation_level_ranges} summarizes the
ranges obtained from the preliminary experiments. A dash indicates that no
usable fixed parameter interval has yet been obtained; it does not imply that
the operator has no effect on parsing performance.

\begin{table*}[t]
    \centering
    \caption{Preliminary degradation-level settings. }
    \label{tab:degradation_level_ranges}
    \scriptsize
    \setlength{\tabcolsep}{3pt}
    \renewcommand{\arraystretch}{1.15}
    \begin{tabularx}{\textwidth}{@{}p{0.18\textwidth}p{0.12\textwidth}XXX@{}}
        \toprule
        Operator & Category & L1 (no noticeable impact) & L2 (mild impact) & L3 (marked impact) \\
        \midrule
        \texttt{gaussian\_blur} & Blur
        & $\sigma=0.15\text{--}0.80$
        & $\sigma=1.10\text{--}1.50$
        & $\sigma=2.00\text{--}3.00$ \\

        \texttt{motion\_blur} & Blur
        & \shortstack[l]{\texttt{kernel\_size}$=3\text{--}31$ (odd)\\$\sigma=2.0\text{--}30.0$\\\texttt{strength}$=6.0$}
        & \shortstack[l]{\texttt{kernel\_size}$=33\text{--}47$ (odd)\\$\sigma=30.1\text{--}45.0$\\\texttt{strength}$=6.0$}
        & \shortstack[l]{\texttt{kernel\_size}$=49\text{--}71$ (odd)\\$\sigma=45.1\text{--}70.0$\\\texttt{strength}$=6.0$} \\

        \texttt{camera\_psf\_blur} & Blur & \multicolumn{3}{c}{Asset-based grading} \\
        \texttt{defocus\_disk} & Blur & \shortstack[l]{--\\(\texttt{radius} to be measured)} & -- & -- \\
        \shortstack[l]{\texttt{poisson\_gaussian\_}\\\texttt{noise}} & Noise & -- & -- & -- \\
        \texttt{jpeg\_compress} & Compression & \texttt{quality}$=15\text{--}94$ & -- & -- \\
        \shortstack[l]{\texttt{right\_angle\_}\\\texttt{rotation}} & Rotation & -- & -- & -- \\
        \texttt{light\_rotation} & Geometry
        & $|\texttt{angle}|=0.2\text{--}4.0^\circ$
        & $|\texttt{angle}|=4.01\text{--}11.0^\circ$
        & $|\texttt{angle}|=11.01\text{--}30.0^\circ$ \\
        \texttt{light\_perspective} & Geometry & -- & -- & -- \\
        \texttt{uv\_flow\_warp} & Geometry & \multicolumn{3}{c}{Asset-based grading} \\

        \texttt{soft\_shadow} & Illumination & -- & -- & -- \\
        \shortstack[l]{\texttt{lighting\_map\_}\\\texttt{overlay}} & Illumination & -- & -- & -- \\
        \texttt{vignetting} & Illumination & -- & -- & -- \\

        \shortstack[l]{\texttt{downsample}\\(\texttt{restore\_size=true})} & \shortstack[l]{Sampling/\\aliasing}
        & \shortstack[l]{\texttt{scale}$=0.45\text{--}0.90$\\\texttt{restore\_size=true}\\\texttt{min\_side=32}}
        & \shortstack[l]{\texttt{scale}$=0.35\text{--}0.44$\\\texttt{restore\_size=true}\\\texttt{min\_side=32}}
        & \shortstack[l]{\texttt{scale}$=0.25\text{--}0.35$\\\texttt{restore\_size=true}\\\texttt{min\_side=32}} \\

        \shortstack[l]{\texttt{downsample}\\(\texttt{restore\_size=false})} & \shortstack[l]{Sampling/\\aliasing}
        & \shortstack[l]{\texttt{scale}$=0.68\text{--}0.90$\\\texttt{restore\_size=false}\\\texttt{min\_side=32}}
        & \shortstack[l]{\texttt{scale}$=0.45\text{--}0.67$\\\texttt{restore\_size=false}\\\texttt{min\_side=32}}
        & \shortstack[l]{\texttt{scale}$=0.35\text{--}0.44$\\\texttt{restore\_size=false}\\\texttt{min\_side=32}} \\

        \texttt{aliasing} & \shortstack[l]{Sampling/\\aliasing} & -- & -- & -- \\
        \texttt{moire} & \shortstack[l]{Sampling/\\aliasing} & -- & -- & -- \\
        \texttt{paper\_texture} & Document medium & \multicolumn{3}{c}{Used for realism; not graded by parsing impact} \\
        \texttt{ink\_bleed} & Document medium & -- & -- & -- \\
        \texttt{dirty\_scanner} & Document medium & -- & -- & -- \\
        \bottomrule
    \end{tabularx}
\end{table*}

\subsection{Enhancement Operators}
\label{app:enhancement_tools}

We use an \emph{enhancement operator} to denote a family of image
transformations with the same functional objective, while a concrete algorithm
or model is treated as an implementation of that operator. The current
environment contains six operator categories: Sharpen, Tone, Dewarp, Rotate,
Denoise, and Resize. Sharpen has two implementations---Laplacian sharpening and
unsharp masking (USM)---while every other operator uses one fixed
implementation. Table~\ref{tab:enhancement_operator_implementations} lists all
implementations and settings.

\begin{table*}[t]
    \centering
    \caption{Implementations and hyperparameter settings of the enhancement
    operators.}
    \label{tab:enhancement_operator_implementations}
    \small
    \setlength{\tabcolsep}{6pt}
    \renewcommand{\arraystretch}{1.15}
    \begin{tabularx}{\textwidth}{@{}p{0.14\textwidth}p{0.38\textwidth}X@{}}
        \toprule
        Operator & Implementation & Hyperparameters or fixed settings \\
        \midrule
        \multirow{2}{*}{Sharpen}
        & Laplacian sharpening & $8$-neighborhood Laplacian operator \\
        & Unsharp masking (USM) & Radius fixed to $5$ \\
        Tone & Adaptive brightness and contrast enhancement & Brightness and contrast parameters determined adaptively from the input image \\
        Dewarp & Trained lightweight dewarping network & Fixed trained model weights at inference time \\
        Rotate & In-plane image rotation & Rotation direction fixed to clockwise \\
        Denoise & Bilateral filtering & Filter kernel fixed to $3\times3$ \\
        Resize & Bilinear interpolation & Interpolation method fixed to bilinear \\
        \bottomrule
    \end{tabularx}
\end{table*}

\section{Data Construction Details}
\label{app:data_construction_details}

\subsection{Data Sources and Filtering}

We assemble clean source pages from public document datasets,
including DocLayNet~\cite{pfitzmann2022doclaynet}, PubLayNet~\cite{zhong2019publaynet}, and DocStruct4M~\cite{hu2024mplug}, and from documents obtained by crawling publicly accessible websites. We balance the
source set across document types, including newspapers, receipts, academic
papers, textbooks, handwritten notes, and financial reports.

The source pages lack page-level parsing references in the
format required for training. To construct these references, we parse each
clean page with MinerU2.5-Pro and PaddleOCR-VL-1.6 and compute the normalized
edit distance (NED) between their outputs. Let the two parsing results be
$\hat y_{\mathrm{MinerU}}$ and $\hat y_{\mathrm{Paddle}}$. We retain only images
satisfying
\[
\operatorname{NED}\!\left(
\hat y_{\mathrm{MinerU}},
\hat y_{\mathrm{Paddle}}
\right)<0.02.
\]

For each retained page, we use the parser outputs
as its page-level parsing pseudo-reference for training. We use close agreement as a practical proxy for clean-page recognizability. If a source
page is already difficult to parse, a low score on its degraded version can
reflect both the original page difficulty and the applied degradation.
Screening for consistent parses on clean pages is intended to reduce this
ambiguity.

\subsection{SFT Data Construction}

We use 1,000 clean document images as SFT base images. Each base image produces
one or two degraded images, and one trajectory is constructed for every
degraded image, yielding approximately 1k SFT trajectories. The data are
constructed using the pre-calibrated degradation levels and simple prior
knowledge about the enhancement tools. Based on the number of degradation
operators applied to an image, we divide the data into single-degradation and
compound-degradation examples.

For a single-degradation example, we apply one L2 or L3 degradation to the
clean image and design an enhancement action using a prior judgment about that
degradation. For a compound-degradation example, we apply one strong L2 or L3
degradation together with several randomly sampled mild L1 degradations. Its
target trajectory contains one enhancement action designed for the strong
degradation and one action designed for a randomly selected mild degradation.

Here, ``designed for'' denotes only a coarse construction prior rather than a
strict one-to-one mapping between degradation and enhancement. For example,
blur is usually paired with \texttt{sharpen}, while downsampling is usually
paired with \texttt{resize}. However, document-medium degradations and some
illumination degradations do not have directly corresponding actions in the
current tool set. These SFT trajectories therefore provide basic behavioral
priors rather than optimal enhancement sequences or fixed
degradation--action mappings. We additionally include images with only mild
degradation or no degradation and use a direct \texttt{parse} call as the
target decision, teaching the model to stop when enhancement is unnecessary.

\subsection{RL Data Construction}

During RL, several degradation operators are randomly selected and composed
for each clean image to produce the initial image for online interaction. The
environment records each operator's type and severity level, where a level
corresponds to an automatically calibrated hyperparameter range. These records
support subsequent targeted sampling of the policy's weak degradation modes.
The environment retains the degradation levels and their parameter ranges,
not the exact hyperparameters used for a particular instance. Later samples
are therefore drawn again from the same type and level ranges rather than
strictly replaying an earlier degradation configuration. RL data contain no
pre-annotated optimal enhancement trajectory: tool selection, execution order,
and stopping are explored online by the current policy.

\subsection{Data Format and GPT-Assisted Annotation}

The SFT construction rules above produce one seed trajectory per degraded
sample, with the enhancement actions or direct parsing decision determined by
the stated rules and tool priors. We use GPT to annotate these trajectories,
primarily by describing the visible image state and degradation phenomena,
rather than by replacing the rules that determine the action trajectory. The
resulting single-trajectory examples serve as SFT seed data for learning to
recognize visual degradation patterns and acquire basic knowledge of the
available enhancement tools.

\section{Historical-Image Revisiting}
\label{app:historical_revisiting}

Historical-image revisiting occurs on 14 of the 1,350 evaluation
pages (1.04\%). In all 14 observed cases, revisiting occurs immediately after the
first enhancement action, with the next enhancement applied to
the original image. For each case, we fix the executed prefix before
the first revisit and exhaustively enumerate legal sequential
continuations from the latest image under the same remaining
enhancement budget, including immediate \texttt{parse}.
Table~\ref{tab:historical_revisiting_cases} shows that AgenticDoc
outperforms this sequential comparator on 12 pages and ties on two,
with no losses and a mean paired gain of 2.12 percentage points.
Although infrequent, revisiting provides measurable recovery when
an earlier enhancement leads to a less favorable branch.

\newcommand{\ADpage}[1]{\texttt{\detokenize{#1}}}

% First line: executed operation whose output was discarded.
% Second line: the new branch starting from the original image.
\newcommand{\ADrollback}[2]{%
  \begin{tabular}[c]{@{}l@{}}
    \sout{\texttt{#1}}\\[-1pt]
    $#2$
  \end{tabular}%
}

\begin{table}[t]
\centering
\footnotesize
\setlength{\tabcolsep}{3pt}
\renewcommand{\arraystretch}{1.12}
\caption{
Revisiting cases on Wild-OmniDocBench.
In AgenticDoc trajectories, the struck-through operation was executed
but its output discarded; the second line restarts from the original
image. The sequential comparator retains the same prefix and remaining
budget. Scores average four feedback parsers (\%);
$\Delta$ is in percentage points.
Only policy-generated \texttt{parse} calls are shown;
budget-exhaustion submission is automatic.
}
\label{tab:historical_revisiting_cases}

\resizebox{\linewidth}{!}{%
\begin{tabular}{@{}llrlrr@{}}
\toprule
Page ID &
\shortstack[l]{AgenticDoc\\trajectory} &
Score &
\shortstack[l]{Best sequential\\trajectory} &
Score &
$\Delta$ \\
\midrule

\ADpage{yanbaoPPT_3290} &
\ADrollback{sharpen}{\mathtt{resize}\to\mathtt{tone}} &
93.93 &
$\mathtt{sharpen}\to\mathtt{tone}\to\mathtt{parse}$ &
84.99 & +8.94 \\

\ADpage{newspaper_e6ddb024_1} &
\ADrollback{resize}{\mathtt{tone}\to\mathtt{dewarp}} &
36.70 &
$\mathtt{resize}\to\mathtt{dewarp}\to\mathtt{tone}$ &
31.60 & +5.10 \\

\ADpage{notes_1ba14cb3_79} &
\ADrollback{dewarp}{\mathtt{sharpen}\to\mathtt{parse}} &
74.30 &
$\mathtt{dewarp}\to\mathtt{resize}\to\mathtt{sharpen}$ &
71.21 & +3.09 \\

\ADpage{PPT_ch7_035} &
\ADrollback{resize}{\mathtt{dewarp}\to\mathtt{parse}} &
94.73 &
$\mathtt{resize}\to\mathtt{dewarp}\to\mathtt{parse}$ &
91.77 & +2.96 \\

\ADpage{PPT_lecture1_007} &
\ADrollback{sharpen}{\mathtt{resize}\to\mathtt{parse}} &
94.11 &
$\mathtt{sharpen}\to\mathtt{resize}\to\mathtt{parse}$ &
92.15 & +1.96 \\

\ADpage{dianzishu_61571237_81} &
\ADrollback{resize}{\mathtt{tone}\to\mathtt{parse}} &
95.52 &
$\mathtt{resize}\to\mathtt{denoise}\to\mathtt{tone}$ &
93.67 & +1.85 \\

\ADpage{putnam_1993_001} &
\ADrollback{resize}{\mathtt{sharpen}\to\mathtt{tone}} &
96.77 &
$\mathtt{resize}\to\mathtt{sharpen}\to\mathtt{tone}$ &
95.08 & +1.69 \\

\ADpage{yanbao_2d0d871a_1} &
\ADrollback{resize}{\mathtt{sharpen}\to\mathtt{parse}} &
99.97 &
$\mathtt{resize}\to\mathtt{sharpen}\to\mathtt{parse}$ &
98.45 & +1.52 \\

\ADpage{jcp2010.12.006_5} &
\ADrollback{denoise}{\mathtt{resize}\to\mathtt{dewarp}} &
96.53 &
$\mathtt{denoise}\to\mathtt{resize}\to\mathtt{parse}$ &
95.44 & +1.09 \\

\ADpage{newspaper_0edcd83c_1} &
\ADrollback{resize}{\mathtt{tone}\to\mathtt{parse}} &
97.87 &
$\mathtt{resize}\to\mathtt{tone}\to\mathtt{parse}$ &
97.18 & +0.69 \\

\ADpage{jiaocai_en_1381} &
\ADrollback{tone}{\mathtt{resize}\to\mathtt{dewarp}} &
100.00 &
$\mathtt{tone}\to\mathtt{dewarp}\to\mathtt{parse}$ &
99.43 & +0.57 \\

\ADpage{jiaocai_2017_0} &
\ADrollback{denoise}{\mathtt{dewarp}\to\mathtt{tone}} &
97.50 &
$\mathtt{denoise}\to\mathtt{dewarp}\to\mathtt{tone}$ &
97.31 & +0.19 \\

\ADpage{PPT_all655920_002} &
\ADrollback{sharpen}{\mathtt{resize}\to\mathtt{parse}} &
100.00 &
$\mathtt{sharpen}\to\mathtt{parse}$ &
100.00 & 0.00 \\

\ADpage{PPT_B14_Claeys_v2_013} &
\ADrollback{tone}{\mathtt{sharpen}\to\mathtt{parse}} &
100.00 &
$\mathtt{tone}\to\mathtt{sharpen}\to\mathtt{parse}$ &
100.00 & 0.00 \\

\midrule
\multicolumn{2}{l}{\textbf{Mean}} &
\textbf{91.28} &  &
\textbf{89.16} & \textbf{+2.12} \\
\bottomrule
\end{tabular}%
}
\end{table}

\section{Qualitative Analysis}

This section presents three examples enhanced by AgenticDoc and reports the
corresponding changes in image parsing scores. For each image, the parsing
score is computed as the mean of the scores produced by PaddleOCR-VL-1.6,
MinerU2.5-Pro, Unlimited-OCR, and OvisOCR2.

\begin{figure}[h]
\centering
\includegraphics[width=0.9\linewidth]{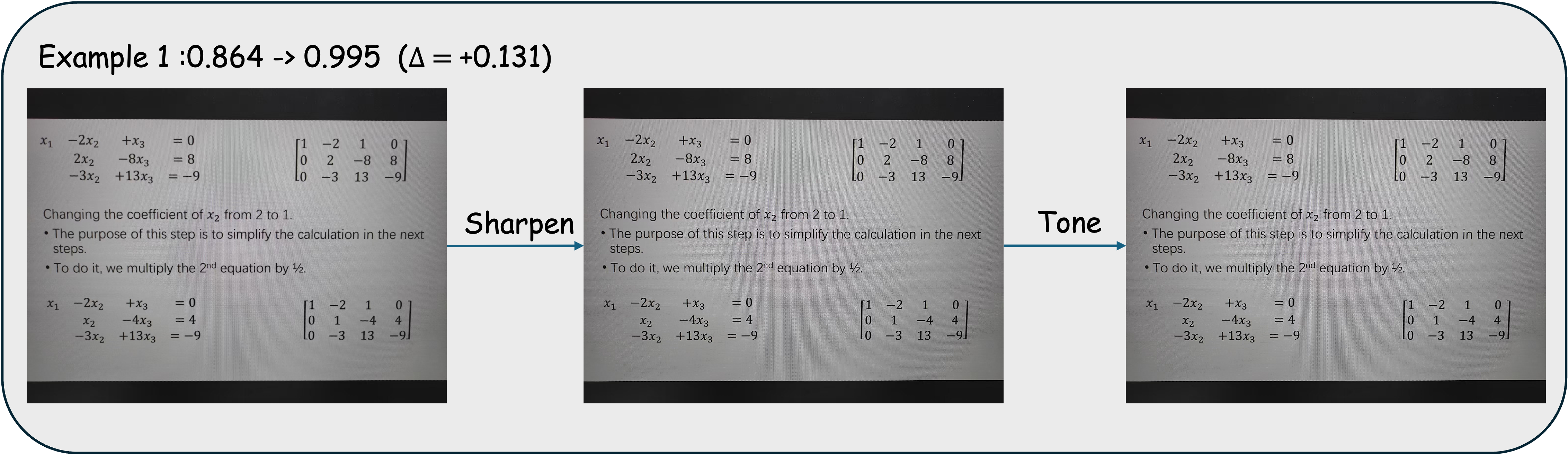}
% \vspace{-1.0em}
\caption{Qualitative case 1}
\label{fig:quality_1}
% \vspace{-1.0em}
\end{figure}

\begin{figure}[h]
\centering
\includegraphics[width=0.6\linewidth]{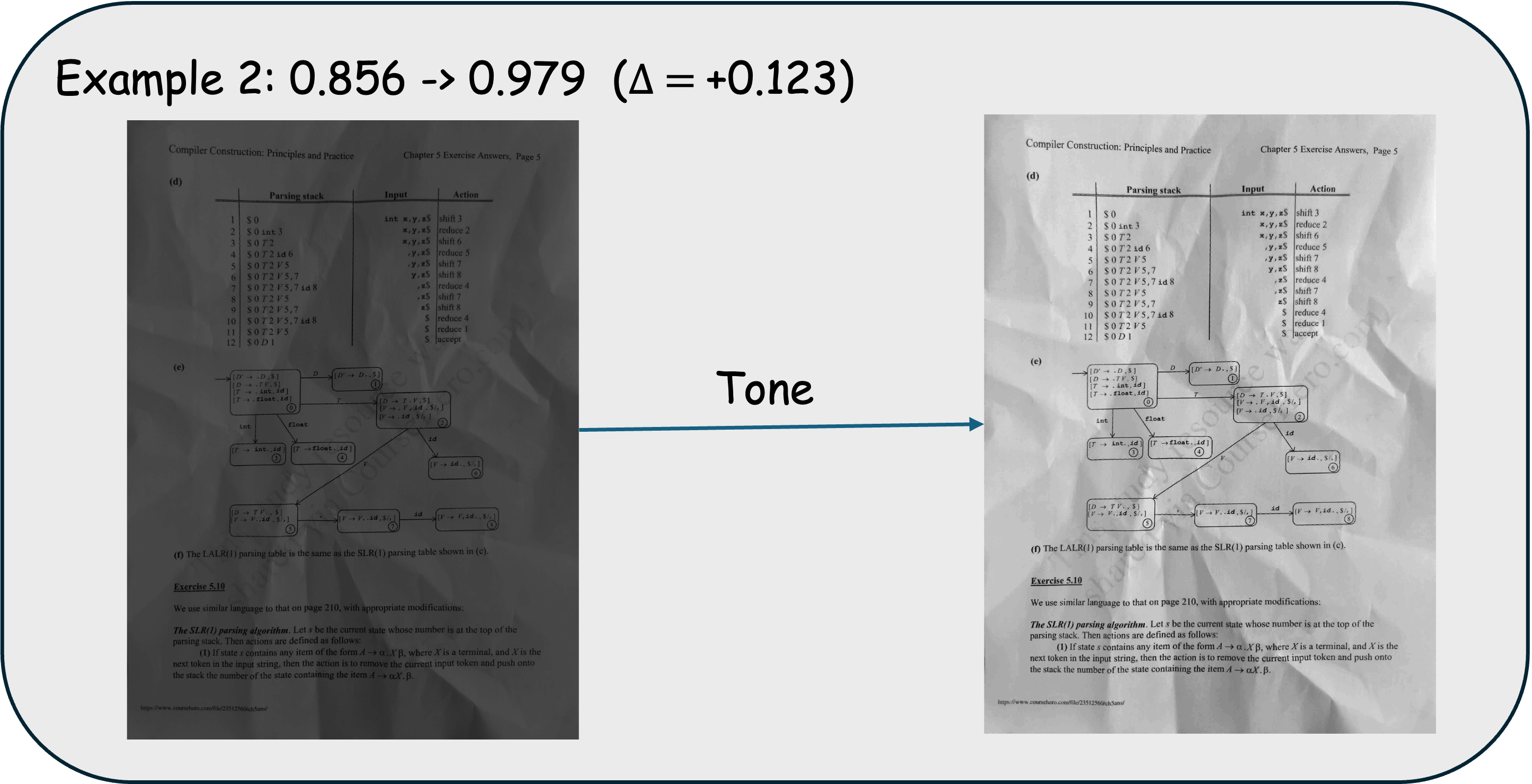}
% \vspace{-1.0em}
\caption{Qualitative case 2}
\label{fig:quality_2}
% \vspace{-1.0em}
\end{figure}

\begin{figure}[h]
\centering
\includegraphics[width=0.9\linewidth]{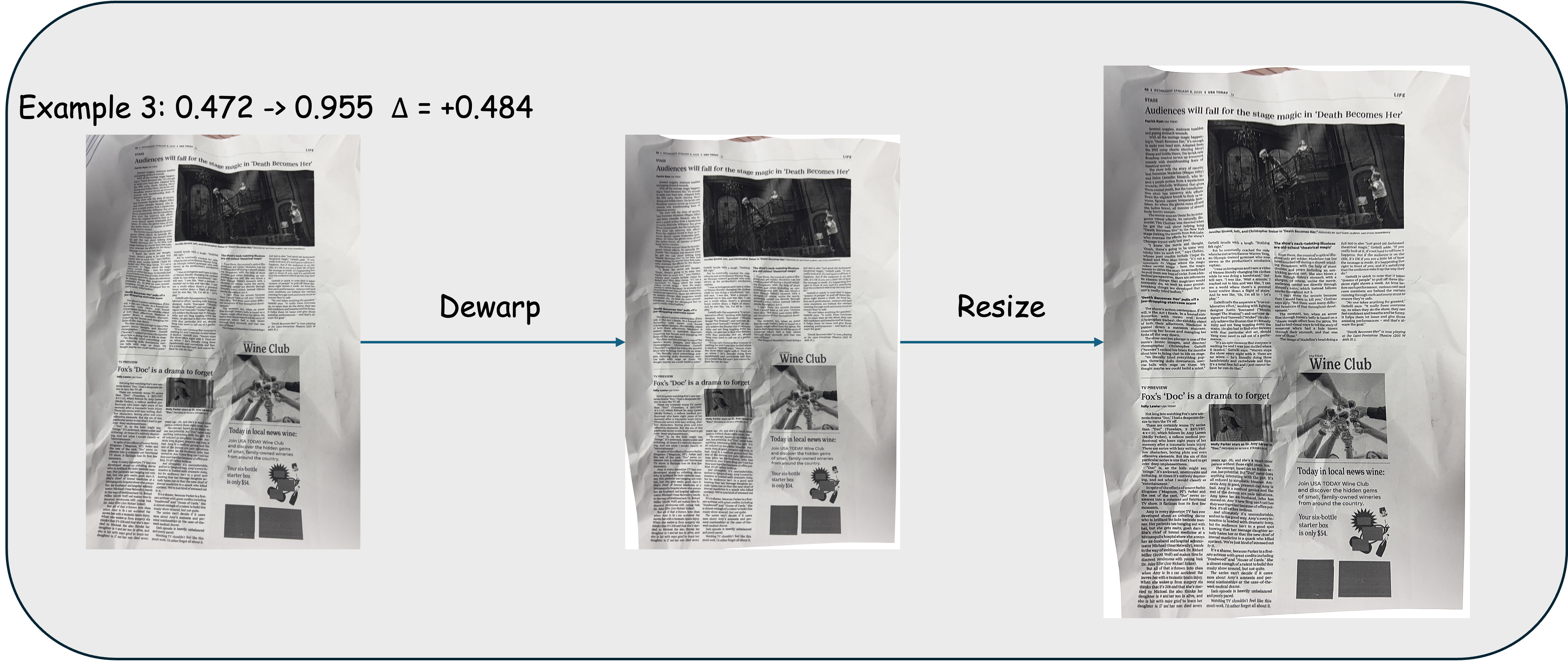}
% \vspace{-1.0em}
\caption{Qualitative case 3}
\label{fig:quality_3}
% \vspace{-1.0em}
\end{figure}
\end{document}

%% file: math_commands.tex
\usepackage{amsmath,amsfonts,bm}

\def\eqref#1{equation~\ref{#1}}
\def\1{\bm{1}}

\DeclareMathAlphabet{\mathsfit}{\encodingdefault}{\sfdefault}{m}{sl}
\SetMathAlphabet{\mathsfit}{bold}{\encodingdefault}{\sfdefault}{bx}{n}